\documentclass[10pt,twocolumn]{article}
\usepackage[margin=0.75in,columnsep=0.25in]{geometry}
\usepackage[font=footnotesize,skip=3pt]{caption}
\usepackage[T1]{fontenc}
\usepackage{times}
\usepackage{graphicx}
\usepackage{microtype}
\usepackage{booktabs}
\usepackage{array}
\usepackage{xcolor}
\usepackage{url}
\usepackage{tikz}
\usetikzlibrary{arrows.meta,decorations.pathreplacing}
\usepackage[colorlinks=true,allcolors=blue!50!black]{hyperref}
\newcommand{\MiB}{\,MiB}
\newcommand{\GiB}{\,GiB}
\graphicspath{{img/}}

\title{Agent Concurrency Beyond Paging:\\Lifecycle-Level Memory Management\\for Fleets of Claude Code Sessions}
\author{\parbox{\dimexpr\textwidth-2\tabcolsep\relax}{\centering\fontsize{11}{14}\selectfont Qichang~Zheng$^{*}$, Xiang~Gu, Pinxue~Guo, Junlinfeng~Hai, Kekun~Han, Zhenhua~Han, Kai~Hu, Bingxuan~Li, Jipeng~Li, Yihuan~Liu, Wei~Shen, Xiaoxing~Wang, Chaoyun~Zhang, Xinyue~Zhang, Rui~Zheng\\[4pt]{\normalsize $^{*}$Independent researcher, \texttt{qichang.zheng2000@gmail.com} (corresponding author)}}}
\date{December 2026}

\makeatletter
\let\lcOldMaketitle\@maketitle
\newcommand{\rasterCaption}{One environment's (D01's) 34 sessions over 72 hours (November 5 to 8), busiest first; an illustration. Orange: \emph{busy} time (generating or running a tool); dots: human messages (511). Right: busy share per session; median 0.5\%, 2.5\% over all rows. Short busy intervals are inked at a minimum opacity (6.6\% of cells): read the bars, not the ink area.}
\renewcommand{\@maketitle}{\lcOldMaketitle\par\vskip 1.0em
  \begingroup\centering
  \includegraphics[width=\textwidth]{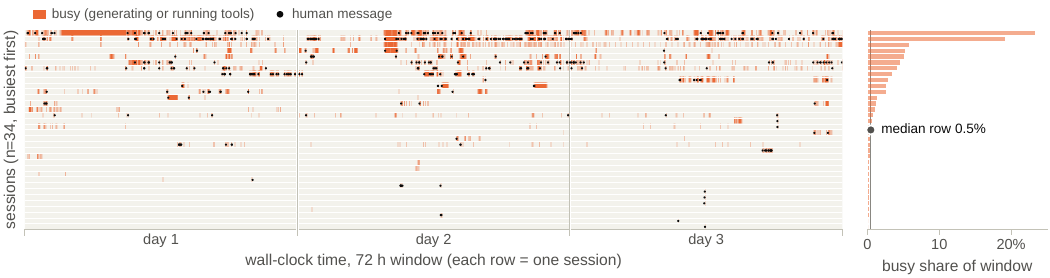}\par\vskip 6pt
  \def\@captype{figure}\refstepcounter{figure}\label{fig:raster}%
  \endgroup\@makecaption{\figurename~\thefigure}{\rasterCaption}\par\vskip 1.2em}
\makeatother
\begin{document}
\maketitle
\begin{abstract}
A developer driving a coding agent such as Claude Code from many terminals has dozens of long-lived sessions, each a JavaScript-runtime process that is rarely busy. We report a deployed design that manages their memory at the \emph{agent lifecycle} layer, not primarily by kernel paging: a session's state lives in a transcript, so it can be shut down and resumed in seconds, and what the OS lacks is the signal that its main process is \emph{parked} until a human message (then it can exit) or the end of its own background task (then only that process can be frozen). In 12 developer environments, independent of policy, the median gap between human messages is 13 minutes and sessions are busy for 4.7\% of their wall-clock time. Over 15 days a per-minute cgroup sampler shows what a session holds at each stage: a median 351\MiB\ while using CPU, 281\MiB\ idle, 222\MiB\ after idle compression, 32\MiB\ frozen and paged out, and nothing once hibernated. By our estimate the mechanisms kept between 74.8 and 83.6\% of the memory sessions would otherwise have held out of RAM, 93 to 96\% of it through hibernation. Most hibernated sessions counted had slept over a day (59\% counting only shorter sleeps): a count-times-size estimate, not a measurement. Per-event medians were within about 12\% of earlier logs; daily medians and the resume tail varied. Freezing sessions waiting on a timer or monitor covered 7\% of freezes, little memory. A second policy (freeze idle sessions after 2, later 5 minutes; hibernate after 30) cut wakes from 694 to 243 a day, but RAM held did not fall (about 11\GiB; 7.0 in a later week) and swap first rose by 5\GiB. Messages to frozen sessions waited longer than resumes (pooled median 5.6 against 4.1\,s); after swap fixes they waited less where read-back held (2.0 against 3.4\,s) but over all of the December 4--5 window 2.4 against 3.6\,s. All results are observational.
\end{abstract}

\section{Introduction}
A developer now opens an agent session per task, repository or experiment, and leaves them open. Across the 12 developer environments we study, 204.8 sessions existed on average in the 46 hours in which all of them ran, of which 20.7 were awake; sessions were busy (generating or running a tool) for only 4.7\% of their wall-clock time (one environment's 72 hours are shown in Figure~\ref{fig:raster}). An awake session is a long-lived JavaScript-runtime process plus tool children that holds a median 281\MiB\ while idle (Section~\ref{sec:stages}); kept resident, dozens of them exceed a memory budget of a few GiB even though CPU is nearly idle.

\paragraph{Insight.} General-purpose operating systems manage memory by pages and processes, and know nothing about what a process is \emph{for}. Two properties of a coding-agent session change the problem. First, it is busy only a small part of its life (Section~\ref{sec:workload}). Second, its state is essentially its transcript: the process can be killed and resumed in a few seconds with the conversation intact. What the OS lacks is not a better swap device but the signal that the main process (the agent loop, with its large heap) is \emph{parked} until an event, and which one. Awaiting a human message, the session can \emph{not have a heap}: exit, and resume from the transcript. Awaiting its own background task, it cannot exit, but its main process can be frozen and paged out while the task runs. Only the agent lifecycle layer knows which case holds, so we argue the decision belongs there; kernel compression and page-out supplement it.

\paragraph{What we report.} We make no claim of a controlled evaluation (Section~\ref{sec:disc}). Contributions:
\begin{enumerate}
\item \textbf{A policy-independent workload characterization} of 12 developer environments: message gaps, generating versus waiting, and the busy fraction.
\item \textbf{A lifecycle-first design} and how it obtains the parked signal; a per-session cgroup confines each step to one session.
\item \textbf{Measurements and pitfalls}: the memory a session holds at each lifecycle stage, over 15 days; an estimate from it that the mechanisms kept between three quarters and four fifths of the memory sessions would otherwise hold out of RAM, almost all of it through hibernation; a late addition, freezing sessions that wait on timers or monitors; and traps that make the kernel mechanisms look more effective than they are.
\item \textbf{A second policy, freeze first} (Section~\ref{sec:policy2}): freezing any idle session after 1 to 5 minutes and hibernating it after 30 cut wakes from hibernation to about a third at $F=2$ minutes (44\% at $F=1$), but did not lower RAM held. Messages to a frozen session (mostly from other sessions) were no faster than to a hibernated one, consistent with slow swap read-back, and faster after the swap fixes where read-back held (median 2.0 against 3.4\,s; 2.4 against 3.6\,s over all of the December 4--5 window); $F=5$ minutes cut freezes by 33 to 44\% against 2 minutes (a replay predicted 35\%) and the share of command thaws within 60\,s of the freeze from 24\% to 14 and 15\%, still above the first policy's 6\%; in single runs on real sessions, reading frozen images back in large batches was a median 1.5 to 2.5 times faster, and in production images whose swap slots lay in longer runs were read back faster (an association over 182 read-backs: Spearman 0.40 on node A and 0.42 adjusted for the restart and other factors; Section~\ref{sec:repack}).
\end{enumerate}

\section{Background and Workload}
\label{sec:bg}
\paragraph{Claude Code sessions.} A session is a process tree: a main process running the agent loop (a JavaScript runtime), plus children for tool calls such as shell commands, language servers and background tasks started with a ``run in background'' option. The conversation is persisted on disk, so a session can be terminated and resumed from its transcript; resumption costs a fresh process and a few seconds (Section~\ref{sec:outcomes}).

\paragraph{Session states.} A session is \emph{busy} while it is generating or running a foreground tool or sub-agent, and \emph{idle} while its process is up but not generating; busy and idle sessions are \emph{awake}. An idle session's main process is \emph{parked} until some event arrives, typically a human message, a timer or its own background task's end. A \emph{hibernated} session's process has been shut down and will be resumed by the next message; awake and hibernated sessions are \emph{alive}.

\begin{table}[t]
\centering
\caption{Data sources: what is recorded, the window, the amount of data, and where it is used. Conversation files contribute timestamps and message kinds only; no message content was collected.}
\label{tab:data}
\vspace{3pt}
{\footnotesize\setlength{\tabcolsep}{3pt}\renewcommand{\arraystretch}{1.05}
\newcolumntype{L}[1]{>{\raggedright\arraybackslash}p{#1}}
\begin{tabular}{@{}L{0.70in}L{0.78in}L{0.74in}L{0.84in}@{}}
\toprule
Source and content & Window & Size & Used for \\
\midrule
Conversation files: timestamps and message kinds only
 & Aug.\ 5 (D01) or Oct.\ 21--Nov.\ 9 (others) to Nov.\ 11
 & 289 files (207 with $\ge$2 human messages)
 & Workload (\S\ref{sec:workload}), Fig.~\ref{fig:raster} \\
\addlinespace[2pt]
Session-state logs: state over time, hibernation and wake events
 & Oct.\ 28--Nov.\ 11
 & 221 sessions (253 seen in all)
 & Hibernated share, wakes (\S\ref{sec:outcomes}); session counts (\S\ref{sec:reclaim}) \\
\addlinespace[2pt]
Mechanism logs: compression, freeze and thaw, page-out, wake failures
 & Nov.\ 7--11 (wake failures from Oct.\ 30)
 & 2{,}760 passes; 542 page-outs; 647 freezes, 638 thaws; 297 wake failures
 & Policy outcomes (\S\ref{sec:outcomes}, \S\ref{sec:reclaim}) \\
\addlinespace[2pt]
Per-minute cgroup sampler (read-only), with that window's state and mechanism logs
 & Nov.\ 11 19:51--Nov.\ 26 19:59 (360.1 h; 74 min excluded)
 & 312 sessions in 12 environments; 835{,}699 + 65{,}199 classified session-minutes; 108{,}053 events
 & Stages (\S\ref{sec:stages}); sizes (\S\ref{sec:reclaim}); later window (\S\ref{sec:robust}) \\
\addlinespace[2pt]
Sampler, state, mechanism and thaw-timing logs under both policies
 & Nov.\ 20--Dec.\ 5, 13:00 (six windows)
 & 17{,}666 paired minutes; 7{,}241 thaw-timing rows
 & Second policy (\S\ref{sec:policy2}) \\
\bottomrule
\end{tabular}}

\end{table}
\paragraph{Setting and data.} We study 12 developer environments (D01--D12), each a Linux container with cgroup v2 and its own memory limit (2 to 5\GiB), on shared machines. D01 is the heaviest: it has the largest memory limit and contributes 64\% of all human-message gaps. The same session manager (a daemon per environment and a coordinator that routes messages) runs in every environment, observes session activity and drives the mechanisms of Section~\ref{sec:design}. Up to November 11 we saw 253 sessions, 4 to 69 per environment. Environments joined at different times: 7 of the 12 were created between November 3 and 9. Table~\ref{tab:data} lists the four data sources: conversation files, from which we extract timestamps and message kinds only; session-state logs; mechanism logs from about November 7, when compression, freezing and page-out shipped (wake failures are logged since October 30); and, for 15 days from November 11 to 26, a read-only per-minute cgroup sampler in all environments together with that window's state and mechanism logs (Section~\ref{sec:stages}). All developers consented to the collection of resource, state and timing data; no message content was collected.

\section{Design}
\label{sec:design}
\begin{figure}[t]
\centering
\definecolor{lcBlue}{HTML}{2A78D6}
\definecolor{lcOrange}{HTML}{EB6834}
\definecolor{lcAqua}{HTML}{1BAF7A}
\definecolor{lcB100}{HTML}{CDE2FB}
\definecolor{lcB200}{HTML}{9EC5F4}
\definecolor{lcB300}{HTML}{6DA7EC}
\definecolor{lcInk}{HTML}{0B0B0B}
\definecolor{lcInk2}{HTML}{52514E}
\definecolor{lcMuted}{HTML}{898781}
\definecolor{lcGrid}{HTML}{E1E0D9}
\providecommand{\lcs}[1]{{\fontsize{6.5}{7.2}\selectfont\color{lcInk2}#1}}
\begin{tikzpicture}[
  font=\sffamily\fontsize{7}{7.8}\selectfont, color=lcInk, x=1in, y=1in,
  st/.style={draw=lcInk2, line width=0.4pt, rounded corners=2pt, minimum width=0.56in,
    minimum height=0.44in, align=center, inner sep=1.5pt, text=lcInk},
  arr/.style={-{Stealth[length=3.2pt,width=2.6pt]}, line width=0.5pt, draw=lcInk2},
  small/.style={font=\sffamily\fontsize{6.5}{7.2}\selectfont, text=lcInk2},
  ]
\node[st, fill=lcOrange!18] (A) at (0.48,0) {\textbf{Busy}\\[-1pt]\lcs{generating,}\\[-2pt]\lcs{tools}};
\node[st, fill=lcAqua!18]   (I) at (1.12,0) {\textbf{Idle,}\\[-1pt]\textbf{awake}\\[-1pt]\lcs{parked}};
\node[st, fill=lcB100]      (C) at (1.76,0) {\textbf{Com-}\\[-1pt]\textbf{pressed}\\[-1pt]\lcs{60\,s idle,}\\[-2pt]\lcs{any scope}};
\node[st, fill=lcB200]      (F) at (2.40,0) {\textbf{Frozen}\\[-1pt]\lcs{bg task,}\\[-2pt]\lcs{no terminal,}\\[-2pt]\lcs{600\,s idle}};
\node[st, fill=lcB300]      (P) at (3.04,0) {\textbf{Paged}\\[-1pt]\textbf{out}\\[-1pt]\lcs{to swap}};
\foreach \a/\b in {A/I,I/C,C/F,F/P} \draw[arr] (\a.east) -- (\b.west);
\input{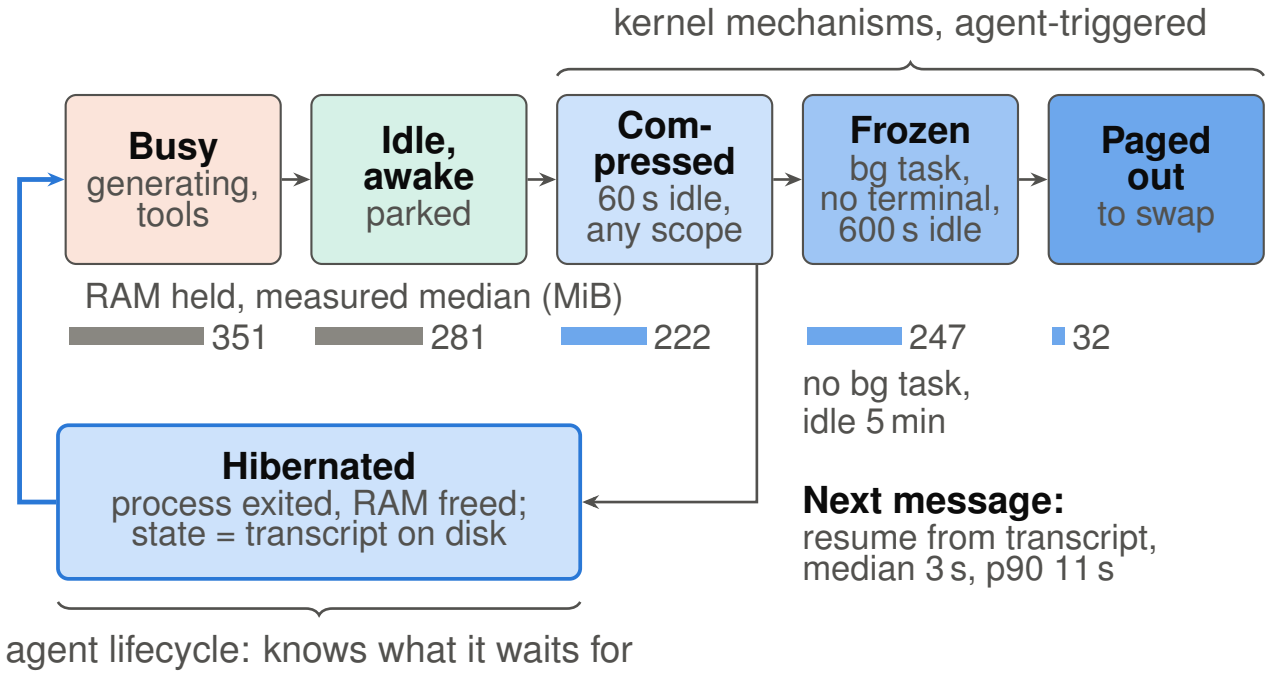}
\node[st, fill=lcB100, draw=lcBlue, line width=0.7pt, minimum width=1.36in, minimum height=0.40in] (H) at (0.86,-0.84)
  {\textbf{Hibernated}\\[-1pt]\lcs{process exited, RAM freed;}\\[-2pt]\lcs{state = transcript on disk}};
\draw[arr] (2.00,-0.22) -- (2.00,-0.84) -- (H.east);
\node[small, anchor=west, align=left] at (2.07,-0.58) {no bg task,\\idle 5\,min};
\draw[arr, draw=lcBlue, line width=0.9pt] (H.west) -- (0.08,-0.84) -- (0.08,0) -- (A.west);
\node[align=left, anchor=west] at (2.07,-0.93) {\textbf{Next message:}\\[-1pt]\lcs{resume from transcript,}\\[-2pt]\lcs{median 3\,s, p90 11\,s}};
\draw[lcInk2, line width=0.5pt, decorate, decoration={brace, amplitude=2.5pt}] (1.48,0.27) -- (3.32,0.27)
  node[midway, above=2.5pt] {kernel mechanisms, agent-triggered};
\draw[lcInk2, line width=0.5pt, decorate, decoration={brace, amplitude=2.5pt, mirror}] (0.18,-1.10) -- (1.54,-1.10)
  node[midway, below=2.5pt] {agent lifecycle: knows what it waits for};
\end{tikzpicture}
\caption{Session lifecycle as a session stays idle. An idle session is compressed (60\,s) and, if it has no background task, hibernated (5 minutes) and resumed by the next message. A session awaiting its own background task, with no terminal attached, instead has only its main process frozen (600\,s) and then paged out to swap. Bars: RAM a session holds at each stage, median measured by the sampler over 15 days (Section~\ref{sec:stages}); stages are measured on different sessions, and the frozen ones hold background tasks. Resume latency: October 28 to November 11 logs; its tail was longer later (Section~\ref{sec:robust}).}
\label{fig:lifecycle}
\end{figure}

Reclamation is layered by cost: cheap layers act early, expensive ones later and on stronger evidence (Figure~\ref{fig:lifecycle}; Table~\ref{tab:design} summarizes each step). Table~\ref{tab:design} lists the first policy's parameters as implemented in the session manager (they are configuration, not measured quantities); the hibernation threshold and some guards changed during the study (dated below).
\begin{table*}[t]
\centering
\caption{What happens to a session as it stays idle: the five mechanisms in the order in which they act, with the signal that triggers each, what it does, what the session keeps or how it returns, and its limits and guards. Parameters are the first policy's, as implemented (the second policy is described at the end of this section); the hibernation threshold and the guards marked with a date changed during the study (see text). Resume latency is from the October 28 to November 11 logs (Section~\ref{sec:outcomes}); its tail was longer and varied by day later (Section~\ref{sec:robust}).}
\label{tab:design}
\vspace{3pt}
{\scriptsize\setlength{\tabcolsep}{3pt}\renewcommand{\arraystretch}{1.05}
\newcolumntype{L}[1]{>{\raggedright\arraybackslash}p{#1}}
\begin{tabular}{@{}L{0.7in}L{1.5in}L{1.6in}L{1.5in}L{1.27in}@{}}
\toprule
Step & Fires when & What it does & Session keeps / coming back & Limits and guards \\
\midrule
Idle compression
 & 60\,s without generation; in its own scope, idle, no background task, no attached terminal
 & Writes \texttt{memory.reclaim} in steps of 32\MiB\ every 2\,s until about 70\% of its anonymous memory is pushed out (the last step can overshoot); pages go to zswap (zstd, zswap pool capped at 37\% of memory)
 & Stays awake (parked); pages stay in the zswap pool
 & Stops early on generation, pressure, file refaults, \texttt{EAGAIN} or 3 steps without progress; shared scope or only background shells left: gentler, at most 1 pass per scope per 10\,min, budgeted to idle main processes, stops at first read-back \\
\addlinespace[2pt]
Hibernation
 & 5\,min idle (configured); no background task, sub-agent, dialog, timer, pending wake-up or message in flight; until Nov.~23 also no human watching (waited 10\,min after a terminal view)
 & Re-checks that the transcript has not grown, then closes the multiplexer session (\texttt{SIGHUP}; \texttt{SIGKILL} if the process outlives 30\,s)
 & Transcript on disk; the next message of any origin resumes it in a fresh process (October 28--November 11 logs: median 3\,s, p90 11\,s; later p90 5 to 50\,s by day, Section~\ref{sec:robust}); unsubmitted input and in-process state are lost
 & Decided by the coordinator; hibernating a session whose background shells have all run for 2\,h is implemented but disabled; from Nov.~22, woken after about 50\,min idle to compact a large transcript \\
\addlinespace[2pt]
Freeze main process
 & 600\,s without generation (and after any command or thaw); at least 1 background task (with the optional switches: or a monitor or timer, with or without a background task); no attached terminal
 & Moves the main process to a separate cgroup and freezes it (\texttt{cgroup.freeze}); background tasks run on in the original cgroup
 & Original cgroup stays charged for its pages; thawed when a background task ends, before a non-read-only command, on terminal input or attach, after 6\,h, 60\,s before a scheduled wake-up, at manager exit, or (switches) 30\,s before a timer fires or on monitor output
 & At most 8 frozen per environment; never when state is unclear, with a monitor or with any timer (except a wake-up at least 5\,min ahead; switches on from Nov.~19, see text); no \texttt{SIGSTOP} (multiplexer re-sends \texttt{SIGCONT}) \\
\addlinespace[2pt]
Page-out of frozen sessions
 & Loop outside the environments scans once per minute; each frozen process, once per freeze
 & \texttt{MADV\_PAGEOUT} on the process's private anonymous mappings; own scope: pages go to a dedicated swap device
 & Process stays frozen until thawed (see above)
 & Needs a pidfd and \texttt{CAP\_SYS\_NICE}; the environment root's \texttt{memory.zswap.max} is zero around the call \\
\addlinespace[2pt]
Write-back valve
 & Opens when the zswap pool exceeds 80\% of its cap, the environment's full stall reaches 5, a reading fails, or the session is frozen
 & Allows write-back from zswap to disk (off in per-session scopes otherwise; shared scopes keep it on)
 & Otherwise idle pages are only compressed
 & Closes after zswap pool $\le$\,60\% and stall $<$\,1 for 10\,min; set at the scope because eligibility is checked along the ancestor chain \\
\bottomrule
\end{tabular}}

\end{table*}

\paragraph{Signals: how the manager knows a session is parked.} Every 5\,s a daemon per environment reads: a status the agent CLI writes per process (idle; busy, including background sub-agents; waiting on a dialog; or ``shell'', only background shells or monitors left); turn markers in the transcript; hooks, whose end-of-turn report counts background tasks and in-session timers; the process tree, where a background task is a direct child of the main process leading its own process session, and one whose output is not a regular file counts as a monitor; the multiplexer's attached clients and unread bytes in the terminal's input queue; persistent timers and self-scheduled wake-ups. There is no single idle clock: compression counts from the last generation by the session or its sub-agents (and from process start); freezing additionally waits 600\,s after any command to the session or a thaw; hibernation, decided by the coordinator, counts from the latest of generation, a message to the session or a wake-up, and until November 23, 19:26 also waited 10 minutes after anyone viewed its terminal (since then, viewing or typing neither delays it nor resets its clock). ``Unclear'' is a third value, not zero: a missing count, an unreadable file or a snapshot older than 20\,s means do nothing, and an unknown terminal counts as attached.

\paragraph{Hibernation (lifecycle layer).} After a configured 5 minutes idle (10 minutes from October 29 to November 6, at least 70 minutes before), a session with nothing pending (until November 23 also: no human watching) is re-checked and its multiplexer session closed (Table~\ref{tab:design}). A message of any origin resumes it from the transcript in a fresh process. From November 22 the coordinator also wakes a session that has been idle for about 50 minutes and has a large transcript, has it compact its conversation, and lets it hibernate again. Hibernating a session whose background shells have all run for 2 hours (stopping them, telling it on resume) is implemented but was disabled, apart from one manual use: it kills wanted work. From the night of December 10 the manager also restarts, and resumes from the transcript, a session whose main process holds over 1{,}536\,MB of anonymous memory and swap (operator's account; design basis: one process that had run 129 hours held 1{,}335\,MB, and 86\,MB after a restart and resume, below the threshold; 129 hours is the age of D12's session restarted by hand, Section~\ref{sec:repack}, not an action of this mechanism); it fired once, on December 14 at 11:07, for an idle session holding 1{,}577\,MB (restarted and resumed at once; the same session crossed the threshold at 09:33 while generating and was held back until idle).

\paragraph{Per-session cgroup.} Each session the manager starts is born in its own cgroup v2 scope under an agents slice (older ones stay in a shared scope): cgroup memory accounting does not follow a migrating process, and in a shared scope \texttt{memory.reclaim} touches busy sessions' pages and refaults cannot be attributed.

\paragraph{Idle compression.} After 60\,s without generation, an idle session in its own scope with no background task and no attached terminal has its scope's \texttt{memory.reclaim} written in small steps until about 70\% of its anonymous memory has been pushed out into zswap (the last 32\MiB\ step can overshoot: the median pass pushed out 73\% of its anonymous memory and 34\% of passes more than 75\%), stopping early at any sign of activity or read-back (Table~\ref{tab:design}). Sessions this pass cannot target (shared scope, or only background shells left) are compressed more gently, at most once per scope every 10 minutes. It was turned off on all nodes on December 7 (operator's account): pages it pushes out keep their swap slots after read-back, so page-outs scatter.

\paragraph{Freezing the main process only.} After 600\,s without generation, a session that has at least one background task and no attached terminal has its main process moved to a separate cgroup and frozen with \texttt{cgroup.freeze}; background tasks run on in the original cgroup, which stays charged for its pages. We do not use \texttt{SIGSTOP}: the terminal multiplexer re-sends \texttt{SIGCONT}. It is thawed when a background task ends, before any non-read-only command to it (e.g.\ a message), on terminal activity, after 6 hours, or when the manager exits (Table~\ref{tab:design} lists all conditions). A later version (November 18) adds two optional switches that also freeze a session whose main process waits on a monitor stream (thawed when the stream produces output) or on in-session timers (thawed 30\,s before one fires), whether or not it also has a background task; D01 had them on from November 19, 02:52, all 12 environments from the evening of November 19 (Section~\ref{sec:monitor}).

\paragraph{Page-out and write-back.} A privileged loop outside the environments (it needs a pidfd and \texttt{CAP\_SYS\_NICE}) pages out each frozen process's private anonymous mappings with \texttt{MADV\_PAGEOUT}, once per freeze; for a session in its own scope, pages go to a dedicated swap device. Write-back from zswap to disk is otherwise off in per-session scopes (shared scopes keep it on), so idle pages are only compressed; a valve opens it under zswap-pool or stall pressure, on a failed reading, or for a frozen session (Table~\ref{tab:design}). It sits at the scope because eligibility is checked along the ancestor chain (Section~\ref{sec:pitfalls}).

\paragraph{A second policy: freeze first, hibernate later.} Everything above is the \emph{first} policy, which Sections~\ref{sec:workload}--\ref{sec:robust} evaluate; under it most returns to an idle session paid a resume. The second policy freezes and pages out the main process of \emph{any} idle session after a short idle time $F$, whatever it awaits, and hibernates it only after a long idle time $H$: the process survives, so a return within $H$ pays a thaw instead of a resume. Idle compression is unchanged (until December 7, above); a command still thaws a frozen session first. Rollout: from about 14:57 on November 26 D01 froze sessions with a background task after 1 minute (3 at first), and from 18:46 idle ones without; from 21:03 that day all 12 environments used $F=1$ minute (with $H$ still 5 minutes); $H=30$ minutes everywhere from November 27, 11:50; $F=2$ minutes everywhere from November 28, 10:54 and $F=5$ minutes from December 1, 15:46 (D10 alone ran $F=1$ minute again from November 30, 11:22 to December 1, 10:50). Since November 27, 14:44 a session that cannot be frozen hibernates after 5 minutes, as before; two fixes on November 29 let more sessions be frozen or hibernated (timers read from the end-of-turn report; never-used sessions hibernate from the start). Until November 28, 05:26 each manager upgrade or restart thawed all frozen sessions; since then they stay frozen. \emph{Thaw path.} A thaw unfreezes the cgroup; from December 1, 17:40 the manager reads the swapped pages back before delivering (at most 5\,s; before, they came back on fault, after a fixed wait (a median 1.5\,s; 0.5\,s or none in the last 5 of the 12 logged deliveries), removed for message deliveries but kept for most thaws for other manager commands, mostly the thaw before hibernation), and from December 3, 22:30 (D01: 21:55) releases their swap copies. Both swap devices were marked non-rotational on December 1 (node B 20:47, node A 23:36; Section~\ref{sec:pitfalls}); node B's grew from 12 to 24\,GB on December 2. On node B, D04 from December 4 caps an awake session's swap at 256\MiB\ (13:46) and reads back for up to 15\,s (15:27); D07 got the cap on December 5, 12:55; both caps were removed on December 6, 09:27 and D04's restored at 23:10 (operator's account). From December 5, 23:30 a freeze was preceded by a repack if 32\,MB or more was on swap (Section~\ref{sec:repack}); it was off from December 6, 09:06 to 17:17 and is on since with a 16\,MB threshold. On December 6 (deployment log) the node service began to read frozen images back in large batches for the manager (D01 from 15:48, all from 17:17) and, from 18:40, to page a session out within about 1\,s of its freeze instead of in a once-a-minute pass; from 21:12 it also rewrote an image once after its page-out if its runs averaged under 256\,KB and it held at least 64\,MB (the repair; operator's account: hung at 21:12:53 on node B and 21:30:31 on node A, off after the restart at 21:47); a node release at 22:46 fixed the hang (operator's account), after which repair-kind page-outs resumed (ours), and node B was restarted at 23:32 (Section~\ref{sec:repack}).

\section{Evidence}
\label{sec:exp}
All numbers are observational and descriptive, merged over the 12 environments; samples from one session or one environment are not independent. Section~\ref{sec:robust} gives the per-environment view.

\subsection{The workload: agents are rarely busy}\label{sec:workload}
\begin{figure}[tbp]
\centering
\includegraphics[width=\columnwidth]{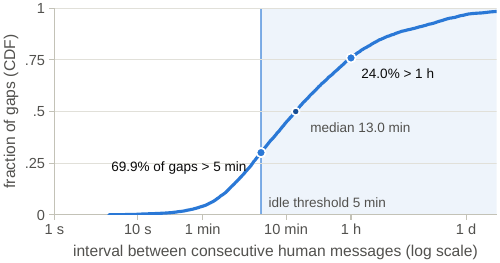}
\caption{Gap between consecutive human messages in a session (log $x$), empirical CDF over all 12 environments merged ($n=12{,}019$ gaps, 289 conversation files): median 13.0 minutes; 69.9\% of gaps exceed 5 minutes and 24.0\% an hour. Shaded: beyond the 5-minute idle threshold. Per-environment medians: Section~\ref{sec:robust}.}
\label{fig:gaps}
\end{figure}

\paragraph{Message gaps (Figure~\ref{fig:gaps}).}
From 12{,}019 gaps between human messages (289 conversation files, 207 with at least two human messages), the median is 783\,s (13 minutes); 69.9\% exceed 5 minutes and 55.2\% exceed 10. Within a turn ($n=11{,}877$), generation (including tool execution) has a median of 212\,s and the idle time after it 222\,s. Busy time (the arriving event is an assistant or tool-result line; no threshold) is 4.7\% of wall-clock time, where a conversation's wall-clock time runs from its first to its last event.

\begin{figure*}[t]
\centering
\includegraphics[width=\textwidth]{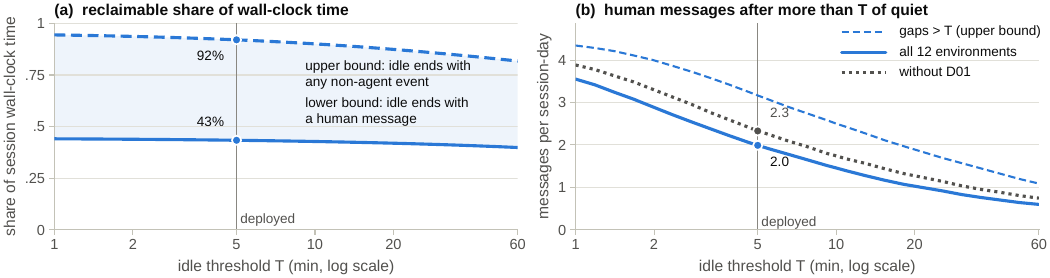}
\caption{Idle threshold $T$ and the workload, from message timestamps only (no policy data; 288 conversation files with positive wall-clock time, 12 environments, 2{,}652 session-days). (a) Share of session wall-clock time in idle periods beyond $T$ (wall-clock weighted over sessions). Solid: lower bound, only idle periods that end with a human message; dashed: upper bound, idle periods that end with any non-agent event. At $T=5$ minutes: 43\% and 92\%. (b) Human messages that follow more than $T$ of quiet, per session-day (sum of first-to-last-event wall-clock times divided by 24\,h): the messages that could find their session hibernated under threshold $T$. Solid: all 12 environments, 2.0 at 5 minutes; dotted: without D01, 2.3; dashed: gaps between consecutive human messages longer than $T$, an upper bound because a gap includes generation time (3.2 at 5 minutes). Vertical line: the deployed 5 minutes.}
\label{fig:threshold}
\end{figure*}

\paragraph{Waiting for a human versus being shelved (Figure~\ref{fig:threshold}).}
Sessions are also left alone for days, which is idle but not ``waiting'', so we give an interval. At a 5-minute idle threshold, the reclaimable share of wall-clock time is at least 43\% counting only idle periods that end with a human message and at most 92\% counting those that end with any non-agent event (a finished background task, a message from another session, a resume); the difference is time in which the session was shelved or awaited its own background work. Between thresholds of 1 and 60 minutes the lower bound moves only from 44\% to 40\% and the upper from 94\% to 82\% (Figure~\ref{fig:threshold}(a)), while the human messages that follow more than that much quiet, and so could find their session hibernated, fall from 3.6 to 0.6 per session-day ((b); counting every gap, including generation time, 4.3 to 1.1). The threshold thus changes the number of messages that could meet a hibernated session far more than the reclaimable share.

\subsection{What a session holds at each stage}\label{sec:stages}
\begin{figure}[tbp]
\centering
\includegraphics[width=\columnwidth]{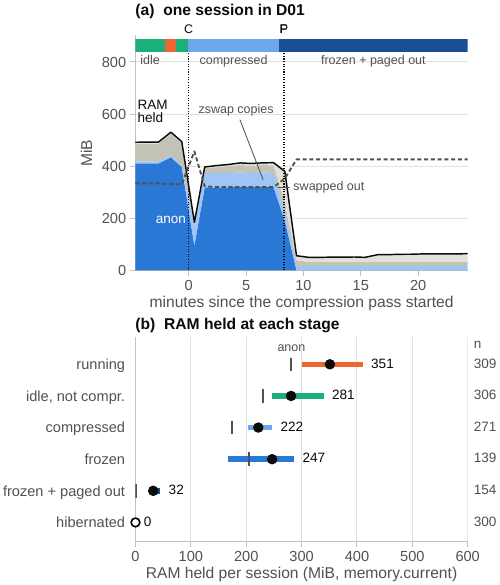}
\caption{Memory a session holds at each stage (per-minute sampler, 15 days from November 11; 312 sessions in 12 environments). (a) One session in D01: stacked RAM held (anonymous, zswap compressed copies, page cache, other); black: \texttt{memory.current}; dashed: \texttt{memory.swap.current}; C: compression pass; P: freeze and page-out. (b) Per stage: dot = median over sessions, bar = p25--p75, tick = median anonymous memory, right = sessions.}
\label{fig:stages}
\end{figure}
\begin{figure}[tbp]
\centering
\includegraphics[width=\columnwidth]{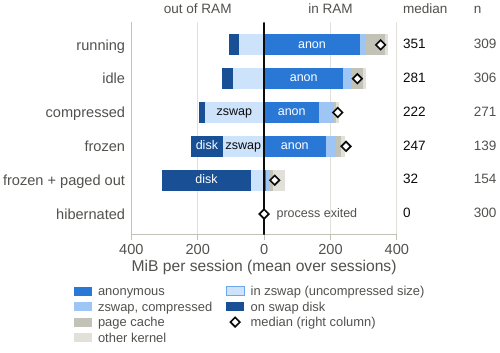}
\caption{What a session holds at each stage. Right of zero: RAM held (anonymous, zswap compressed copies, page cache, other kernel memory; together \texttt{memory.current}). Left of zero: memory not in RAM (uncompressed size of pages held in zswap; pages on the swap device). Bars are means over sessions of per-session means, so the parts add up; diamond and right-hand column: median over sessions of the per-session median \texttt{memory.current} (MiB); $n$ = sessions. Frozen = frozen before the page-out call; its on-disk part is consistent with write-back from zswap being open while a session is frozen (Section~\ref{sec:design}). Hibernated sessions have exited and hold nothing in RAM or on swap.}
\label{fig:composition}
\end{figure}
A read-only sampler reads every session's cgroup once a minute in all environments. We have 15 days, November 11, 19:51 to November 26, 19:59 (360.1 hours; 43{,}206 sampling rounds on node A and node B): 312 identified sessions in all 12 environments. A 74-minute window on node A, perturbed by an unrelated full read of conversation files, is excluded, and environments created after November 11 are not included. Logs rotate at their source, so the final event export lacks the first days of six environments' manager logs and of both machines' page-out logs, and the first four hours of the lifecycle log; we add those rows (27{,}803, to the export's 80{,}250) from five earlier exports, each of which agrees with the newer data wherever both have rows. D04's manager log from November 12, 20:00 to November 13, 18:14 (22.2 hours) is in none of them, so D04's compression and freeze counts for those two days, and its freeze total, are lower bounds. Some manager logs fall quiet for many hours (D03 for 82.5 hours from November 21). The sampler tells idleness from a hole: of 48 stretches of more than 10 hours, 46 had at most 33 session-minutes above 50\MiB, against 9{,}531 in D04's known hole; D05's from November 22, 01:48 to 12:50 has 689 and may be a logging gap.

\paragraph{Changes during the window.} The hibernation threshold stayed at 5 minutes and hibernating sessions with long-running background shells stayed off, but much else changed: node A's memory was reduced on November 16; seven moves: six environments moved from node A to node B (D04, D02 and D12 on November 13, 15 and 18; D09, D06 and D03 on November 24, between 02:27 and 02:55) and D02 back to node A on November 24 at 02:07 (D02 had no session sampled before November 12, 23:56); a manager version that reads the agent binary into the page cache before resuming a session went live on November 18, 04:49; freezing of sessions that wait on a timer or a monitor (Section~\ref{sec:design}) came on in D01 on November 19, 02:52 and in all environments that evening; from November 22 (in all environments from about 16:38) the coordinator woke idle sessions with large transcripts to compact them; and from November 23, 19:26 viewing a session no longer delayed its hibernation. From about 14:57 on November 26 D01 froze sessions with a background task after 1 minute (3 at first) instead of 10 (110 freezes at 2 minutes or less before 20:00), and in its last 74 minutes a further switch froze idle sessions even without a background task, timer or monitor (the start of the second policy, Section~\ref{sec:policy2}); its 30 freezes count as ordinary freezes here and are left out of Section~\ref{sec:monitor}. Freezing is switched per environment and we could not reconstruct the switches' history, but all 12 environments logged freezes, at very different rates (8 each in D06 and D11, more than 1{,}500 each in D01 and D04).

\begin{figure*}[t]
\centering
\includegraphics[width=\textwidth]{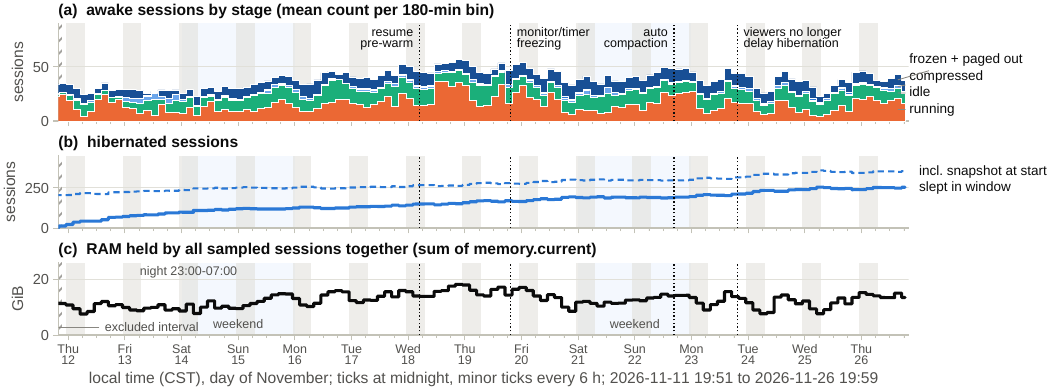}
\caption{The 15 sampled days (November 11, 19:51 to 26, 19:59, local time; 3-hour bins; 12 environments on two machines). (a) Awake sessions per stage, stacked. (b) Hibernated sessions. Solid: went to sleep in the window and not woken since (mean 158.4; it misses sessions already asleep at the start and counts any closed after sleeping). Dashed: the same replay from a snapshot at the window start (mean 279.8; may overcount, Section~\ref{sec:reclaim}). (c) Sum of \texttt{memory.current} over all sampled sessions. Gray: night; blue: weekend; dotted lines: the resume pre-warm (November 18, 04:49), timer and monitor freezing in all environments (November 19, 19:25), automatic compaction (November 22, 16:38), viewers no longer delaying hibernation (November 23, 19:26); hatched: the 74 excluded minutes (drawn as measured). Not drawn: node A's memory reduction (November 16, 21:51), D01's earlier timer and monitor freezing (November 19, 02:52) and the seven environment moves.}
\label{fig:day}
\end{figure*}

\paragraph{Stages.} Each session-minute gets a stage from lifecycle and mechanism events (835{,}699 samples) or, where they cannot decide, from the sample's own state (65{,}199): \emph{running} if the session's CPU rate is at least 0.028 cores (a valley in its distribution; background tasks count), \emph{compressed} after a pass until the session runs again or reads most of its memory back, \emph{paged out} after a page-out to disk while frozen. On the 460{,}344 samples with a mechanism-stage event label the two rules agree on 81.9\% (71\% for idle versus compressed), optimistically, since the state thresholds were fitted to those labels. The cut is not stable (its valley was at 0.045 cores in the one-day export): halving or doubling it moves the median of running sessions between 336.2 and 354.7\MiB, of idle sessions between 267.6 and 310.8\MiB\ and of compressed ones between 202.8 and 229.2\MiB, order unchanged; the running count in Figure~\ref{fig:day}(a) depends on it.

Figure~\ref{fig:stages}(b) gives \texttt{memory.current} per stage (median over per-session medians; session counts in Figure~\ref{fig:composition}): it falls from 351\MiB\ while running to 32\MiB\ frozen and paged out and zero hibernated. Frozen before page-out, a session holds 247\MiB\ at the per-session median ($n=139$ in 11 environments) but only 140\MiB\ over all 7{,}583 frozen minutes: in half of them it held at most 5.4\MiB\ of anonymous memory, the rest being compressed or on disk. Figure~\ref{fig:composition} shows what the amounts consist of (medians here, means in the figure). A compressed session holds 175\MiB\ anonymous plus 41\MiB\ of compressed copies in the zswap pool, which are RAM too, standing for 165\MiB\ of uncompressed pages; a paged-out one holds 4.2\MiB\ of compressed copies and 261\MiB\ on disk.

\begin{figure}[tbp]
\centering
\includegraphics[width=\columnwidth]{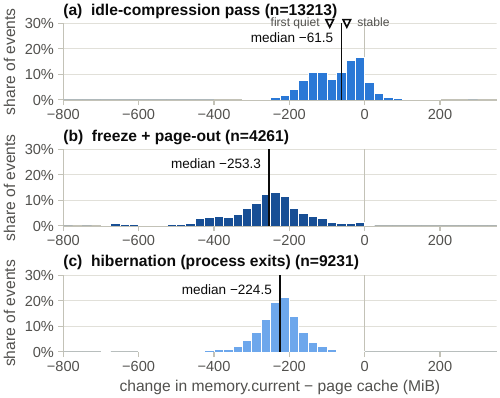}
\caption{Change in \texttt{memory.current} minus page cache per event in the 15 days (after minus before; negative = released from RAM); 25\MiB\ bins, bar height = share of the panel's events. (a) Idle-compression pass, first sample of the session within 90\,s after the pass ($n=13{,}213$); triangles: medians of the two other pairing rules (first quiet sample, $n=8{,}537$; stable, $n=5{,}920$). (b) Freeze and page-out: last sample before the freeze to the first stable sample after the first disk page-out ($n=4{,}261$). (c) Hibernation: what the session held at the last sample before the exit event is what exiting releases ($n=9{,}231$). Vertical line: median.}
\label{fig:transitions}
\end{figure}
Figure~\ref{fig:transitions} gives the change per event. Within one session, a compression pass lowered \texttt{memory.current} minus page cache by a median 61.5\MiB\ with the first sample after the pass (297 sessions, 12 environments; anonymous memory $-82.2$), by 92.8\MiB\ with the first sample from a quiet session (275 sessions; anonymous $-123.2$), and by 47.3\MiB\ when only passes after which the session stayed quiet and its memory settled are kept (5{,}920 of 13{,}432 passes, 259 sessions; medians of \texttt{memory.current} 356.8 before and 239.7 after, anonymous $-68.5$). The three rules give a range, not repeated measurements. Freeze and page-out lowered \texttt{memory.current} minus page cache by a median per-event drop of 253.3\MiB\ (151 sessions, 12 environments). At the moment of hibernation (the last sample before the exit event; 301 sessions, 12 environments), a session held 224.5\MiB\ (p25--p75 194.0--258.9; 231.3 per session) of \texttt{memory.current} minus page cache, which is what exiting releases: anonymous memory, compressed copies, swap cache and kernel memory. This is below the median anonymous memory before a compression pass in the earlier logs (241\MiB, 2{,}760 passes), because sessions are mostly idle (5{,}238) or already compressed (3{,}017) when they exit; 930 were running (258 of them sampled during the shutdown, which took a median 2.0\,s, p75 4.0\,s, over all 9{,}252 exits).

\begin{figure}[tbp]
\centering
\includegraphics[width=\columnwidth]{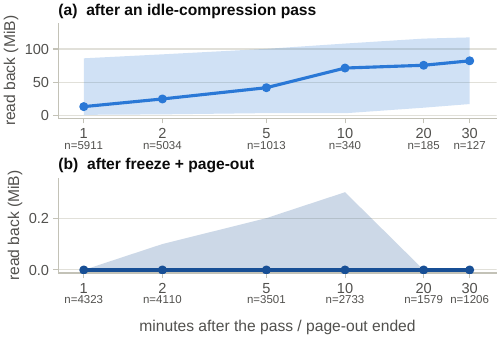}
\caption{Anonymous memory read back into RAM after (a) an idle-compression pass that pushed out more than 0\MiB\ and (b) freeze and page-out, by minutes after the event (log axis). $y$ = anonymous memory at the offset minus at the baseline (lowest sample within 150\,s after the event); line = median over (event, offset) pairs, band = p25--p75; $n$ = pairs at that offset. Series stop when the session resumes work, is frozen, hibernates or leaves the window. 15-day sampler window.}
\label{fig:readback}
\end{figure}
Read-back after compression is small at first but not always, and it grows (Figure~\ref{fig:readback}): one minute after a pass, anonymous memory had grown a median 12.9\MiB\ above its post-pass low, but by 85.9\MiB\ or more in a quarter of passes (48\% or more of what the pass had pushed out; 5{,}911 passes, 267 sessions); the median grows to 41.5\MiB\ at 5 minutes and 82.1\MiB\ at 30 minutes (about half of what the pass had pushed out), on fewer passes (1{,}013 and 127) because most sessions hibernate or resume work first. Paged-out sessions read back almost nothing: a median 0.0\MiB\ at every offset up to 30 minutes (1{,}206 pairs at 30 minutes).

\begin{figure*}[t]
\centering
\includegraphics[width=\textwidth]{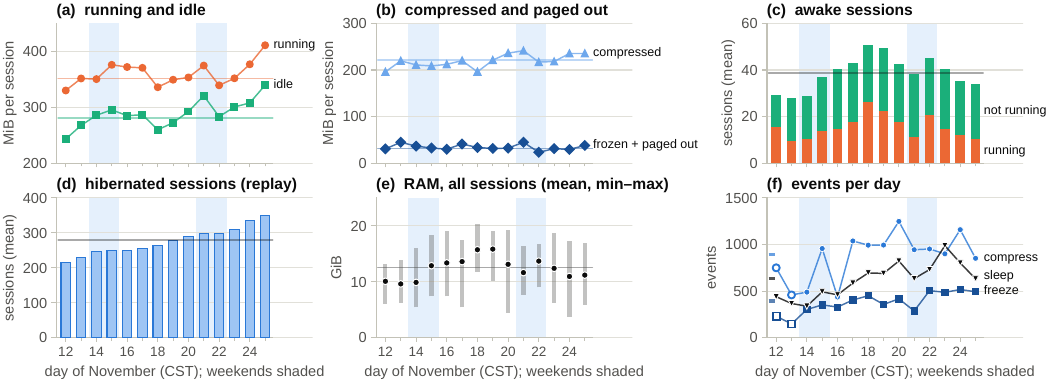}
\caption{The 14 full days of Figure~\ref{fig:day}, by local calendar day (weekends shaded). (a, b) Median over sessions of the per-session median \texttt{memory.current} in the day, per stage. (c) Awake sessions (mean), running and not. (d) Hibernated sessions (mean of the replay of Figure~\ref{fig:day}(b), dashed; may overcount). (e) RAM held by all sampled sessions: mean and range over one-minute rounds. (f) Compression, freeze and sleep events per day (wake events, almost equal to sleep, omitted); hollow markers: November 12 and 13, on which D04's manager log is partly missing (Section~\ref{sec:stages}), so those compression and freeze counts are lower bounds. Faint lines in (a)--(e) and short marks at the left edge in (f): whole-window values ((f): count / 15.01 days), which include the partial days of November 11 and 26. Descriptive only.}
\label{fig:days}
\end{figure*}
\paragraph{Day by day (Figures~\ref{fig:day} and~\ref{fig:days}).} On average 38.8 sessions were awake per 3-hour bin (22.3 to 57.0): 15.9 running, 11.6 idle, 9.3 frozen and paged out, 1.5 compressed, 0.3 frozen (the rounded stage means add to 38.6; unrounded, to 38.76). Together they held 7.6 to 18.3\GiB\ in 3-hour means (mean 12.5\GiB). The replayed hibernated count (Section~\ref{sec:reclaim}) rose from 204.6 sessions on the first evening to 351.1 on the last, partial day, mostly real growth: 180 sessions began in the window and 132 of them were hibernated at its end. The order of the stages holds every day, but the days are not stationary: per-day medians range from 330.0 to 410.9\MiB\ running and from 243.2 to 339.6\MiB\ idle, both highest on November 25. None of the changes of the window can be separated from the daily pattern or from each other.

\subsection{Policy outcomes}\label{sec:outcomes}
\begin{figure}[!tb]
\centering
\includegraphics[width=\columnwidth]{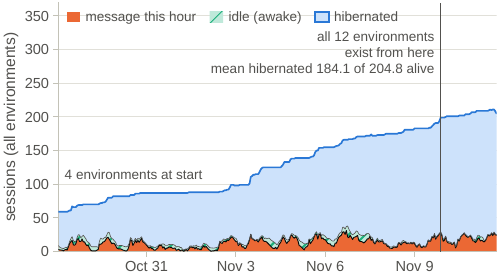}
\caption{Sessions by state, hourly sums over 12 environments, October 28 to November 11; from November 9, 21:00 (vertical line) all 12 environments exist. Orange: sessions with a message in that hour (the whole hour counts, overstating busy time).}
\label{fig:f1}
\end{figure}
\begin{figure}[!tb]
\centering
\includegraphics[width=\columnwidth]{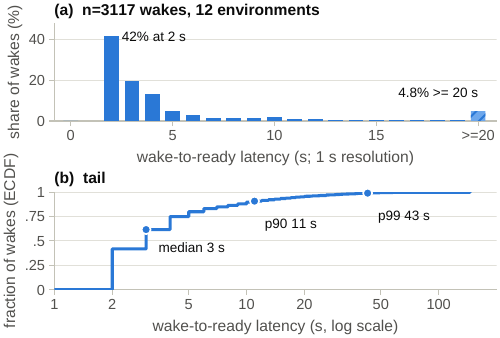}
\caption{Wake-to-ready latency of hibernated sessions ($n=3{,}117$ paired wakes, 12 environments, October 28 to November 11; timestamps are whole seconds). (a) Share of wakes per second; the last bar combines wakes of 20\,s or more (4.8\%). (b) ECDF on a log axis: median 3\,s, p90 11\,s, p99 43\,s. Wakes with no following ready event are not in the sample.}
\label{fig:wake}
\end{figure}
\begin{figure*}[t]
\centering
\includegraphics[width=\textwidth]{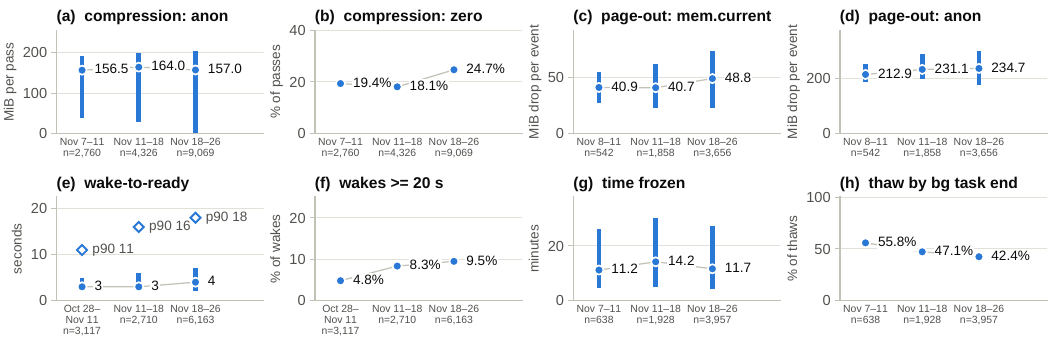}
\caption{Per-event measurements in the earlier logs (to November 11; each tick label gives the panel's range) and in the 15 days (without the 74 excluded minutes), split at the pre-warm version of November 18, 04:49; the last column also spans every later change of Section~\ref{sec:stages}; $n$ under each column. Dot = median, bar = p25--p75, diamond = p90; (b), (f), (h) are shares. (a, b) Anonymous memory pushed out per compression pass; passes that pushed out nothing. (c, d) \texttt{memory.current} and anonymous memory dropped per freeze-and-page-out event to disk. (e, f) Wake-to-ready latency of paired wakes; wakes of 20\,s or more. (g, h) Time frozen before a thaw (capped at 6\,h); thaws after a background task ended.}
\label{fig:replication}
\end{figure*}
\paragraph{Hibernation and wake latency (Figures~\ref{fig:f1} and~\ref{fig:wake}).}
In the 46 hours in which all 12 environments existed, 89.9\% of alive session time was hibernated; over the whole window, with a growing population, 87.6\% (221 sessions in the state logs, of the 253 seen). This is what our \emph{policy} achieved, not a property of the workload. A resume took a median 3\,s from wake to ready (p90 11\,s; 4.8\% took 20\,s or more; $n=3{,}117$ wakes; Figure~\ref{fig:wake}); 111 of 3{,}228 wakes never became ready and are not in the sample, so the tail may be underestimated. Under the current 5-minute threshold, a human message after a gap of more than 5 minutes (69.9\% of gaps) can find its session hibernated and then pays this latency; we did not count how often it did.

\paragraph{Freezes and wake failures.}
Of 638 thaws from about November 7, 356 followed the end of a background task and 232 a command addressed to the session; a session stayed frozen for a median 11.2 minutes (p90 61 minutes, at most the 6-hour cap; Figure~\ref{fig:replication}(g, h)). In these logs, wakes fail mostly at admission: 232 of 297 logged wake failures found the machine at its session cap (for the 15 days, see Section~\ref{sec:robust}).

\paragraph{Compression and page-out per event (Figure~\ref{fig:replication}, first columns).}
Compression ran in all 12 environments; the median pass pushed out 156.5\MiB\ of anonymous memory (19.4\% of 2{,}760 passes pushed out nothing), mostly into zswap. ``Pushed out'' means pages were moved, not that memory was freed. Across a page-out call, \texttt{memory.current} fell by a median of only 40.9\MiB\ (15.7\%; 542 events), while anonymous memory fell by 212.9\MiB; the follow-up \texttt{memory.reclaim} frees the rest (Sections~\ref{sec:stages} and~\ref{sec:pitfalls}). Pooled over the 15 days these medians are within 12\% of the earlier ones, but after the pre-warm version the page-out drop is 19.3\% higher (Section~\ref{sec:robust}).

\subsection{How much did each mechanism keep out of RAM?}\label{sec:reclaim}
\begin{figure}[!tb]
\centering
\includegraphics[width=\columnwidth]{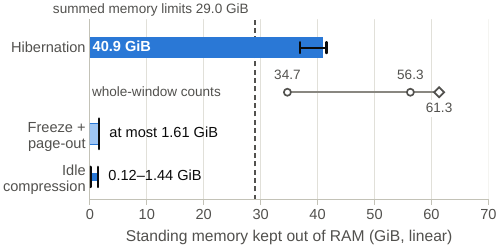}
\caption{Estimated standing memory kept out of RAM over the 20-hour window of November 10--11 (GiB of \texttt{memory.current} minus page cache): mean sessions in the state there $\times$ what one session releases in the 15 days that follow (Section~\ref{sec:stages}). Hibernation: whisker from the size of the first 24 hours to the window's mean size (not a confidence interval). Freeze and page-out: an upper estimate. Idle compression: from idle awake sessions $\times$ the strict-rule drop to unfrozen awake sessions $\times$ the first-quiet drop. Dashed: the 12 environments' summed memory limits. Circles and diamond: sessions counted over the 15 days $\times$ 224.5\MiB: events only (mean; end of window) and replayed from a snapshot (may overcount).}
\label{fig:standing}
\end{figure}
Figure~\ref{fig:standing} uses a 20-hour window in which all 12 environments had sessions and logged compression (November 10, 23:00 to 11, 19:00). \emph{Hibernation}: 186.5 hibernated sessions on average, each releasing the 224.5\MiB\ measured at hibernation, give 40.9\GiB, 1.41 times the environments' memory limits as configured on November 11 (29{,}696\MiB; limits changed during the window, so the ratio is approximate). \emph{Freeze and page-out} gives at most 1.61\GiB\ in that window, since not every frozen session was paged out (about 2.4\GiB\ with the 15-day sampler mean of 9.6 frozen or paged-out sessions). \emph{Compression}: even counting all 15.9 unfrozen awake sessions and the larger per-pass drop, the bound is 1.44\GiB, 28.4 times below hibernation's. The size is measured on 9{,}231 hibernations of 301 sessions in the 15 days and varies by day (202.1 to 256.1\MiB\ on full days): median 202.4\MiB\ in the first 24 hours (36.9\GiB, 1.27 times the limits), 224.5\MiB\ over the window (40.9\GiB), mean 228.2\MiB\ (41.6\GiB). The count is largely sessions not in use: of the 206 sessions hibernated when the window began, 146 had slept more than a day, 73 more than a week, and 101 (49\%) had no event in the window. That each would otherwise hold 225\MiB\ is the weakest part: cold pages would be pushed out, or the user would close the session. Counting over the 15 days instead (Figure~\ref{fig:standing}, circles and diamond), an events-only count, which misses sessions already asleep at the window's start and counts any closed after sleeping (the lifecycle log has no event for closing a session), gives 158.4 sessions and 34.7\GiB\ (1.20 times the limits), and 257 sessions and 56.3\GiB\ (1.94 times) at its end; the snapshot replay gives 279.8 sessions and 61.3\GiB\ (2.12 times) but keeps sessions never woken, including any deleted without an event. The comparison assumes that without hibernation the other mechanisms would not have saved much more, which only a controlled run could test. Our data therefore \emph{suggest} that hibernation was the larger lever on every count (about 35\GiB\ on the events-only mean, against at most 2.4 and 1.4\GiB\ for freeze and page-out and for compression); they do not show it.

\paragraph{Overall share.} Over the 360 sampled hours we compare what the mechanisms kept out of RAM with what all sampled sessions held (a mean 12.5\GiB, Figure~\ref{fig:day}(c)). Kept out is hibernated sessions $\times$ 224.5\MiB, plus frozen or frozen and paged-out sessions (a mean 9.6, Figure~\ref{fig:day}(a)) $\times$ 253.3\MiB, plus compressed sessions (a mean 1.5) $\times$ the per-pass drop (47.3\MiB\ by the strict rule with the events-only count, 92.8 by the first-quiet rule with the replay). Counting hibernated sessions by the events-only mean (158.4) or by the snapshot replay (a mean 279.8, an overcount), kept out is 37.2 or 63.9\GiB: 74.8 or 83.6\% of what sessions would otherwise have held (kept out plus held), 93 to 96\% of it through hibernation, 4 to 6\% through freeze and page-out and about 0.2\% through compression. We give the range, not a point value: the events-only count is no lower bound (the log has no event for closing a session), and most sessions it counts had been asleep long (of the 257 at the end, 169 for more than a day, 57 for more than seven days). Counting only sessions asleep for less than 6 hours when counted (a mean 34.5), 24 hours (70.2) and 7 days (142.8) gives 44, 59 and 73\%, against 75\% for any age. The caveats above apply in full: counts and sizes come from different estimators, and the share assumes that each session would otherwise have held what it held when the mechanism acted.

\subsection{Freezing sessions that wait on a timer or monitor}\label{sec:monitor}
The optional switches of Section~\ref{sec:design} freeze a session whose main process waits on an in-session timer or a monitor stream, whether or not it also has a background task. They came on in D01 on November 19, 02:52 and everywhere at 19:25 that day; a fix at 15:33 removed two races (a freeze just as a timer fired; a gap in a monitor's batched output). From November 19, 03:12 every freeze record says whether a timer or a monitor was pending; 6 freezes in D04 that record neither, nor a background task, are left out.

\paragraph{How often, how long, how much.} Such freezes are few: 401 of the 5{,}869 in the window (6.8\%; 11.7\% of the 3{,}320 after 19:25 on November 19, and 7 to 17\% of each day's from November 20), in 19 sessions of 5 environments (D01 238, D04 117, D08 32, D12 9, D02 5). Timers account for 372 (16 sessions in D01, D04 and D08), monitors for 29 (6 sessions). These groups overlap the background-task group: all 29 monitor freezes and 64 of the 372 timer freezes also held a background task (a monitor stream may itself be counted as one; the record cannot tell). The other 308 timer freezes (5.2\% of all, 8.9\% of those after 19:25 on November 19; 15 sessions) held none: only these would not have been frozen before. Timer-only freezes last a median 51 minutes (p90 5.3 hours), timer freezes with a background task 10 minutes and monitor freezes 7.2 minutes, against 10.6 minutes for the background-task freezes from November 19, 03:11 on. Otherwise they behave like other freezes: a per-session median 276\MiB\ before the freeze and 38\MiB\ while frozen (background-task sessions 270 and 38); 93\% were followed by a page-out (82\% to disk), which lowered \texttt{memory.current} minus page cache by a median 234\MiB\ (background tasks 254). A mean 1.46 sessions were frozen this way over the window and 2.96 once all environments had the switches, keeping 0.33 and 0.68\GiB\ out of RAM: 14 and 25\% of what all freezes kept out in the same periods, under 2\% of what hibernation did (Section~\ref{sec:reclaim}).

\paragraph{Timeliness and missed output.} Only 48 of the 370 thawed timer freezes (13\%) ended when the timer came due; most were thawed first by a command to the session (178) or a manager exit (89). The logs do not record the timer's fire time, so lateness cannot be measured. Of the 29 monitor freezes, 9 ended on output (after a median 321\,s) and 6 when a monitor check came due. No thaw names an unreadable monitor or a race as its reason, while all other reasons occur; output that arrived without any thaw would not be logged.

\paragraph{Before and after.} Between November 12--18 and 20--25 (medians of daily values), frozen and paged-out session-minutes rose 1.39-fold, the RAM held by all sampled sessions fell from 12.9 to 12.0\GiB\ and awake sessions rose from 36.8 to 39.5; per environment the changes go both ways. Compaction, the viewer rule, four environment moves and other users and work also changed, so the comparison attributes nothing to the switches, whose direct effect (0.3 to 0.7\GiB) is smaller than these swings.

\subsection{Robustness across environments}\label{sec:robust}
\begin{figure*}[t]
\centering
\includegraphics[width=\textwidth]{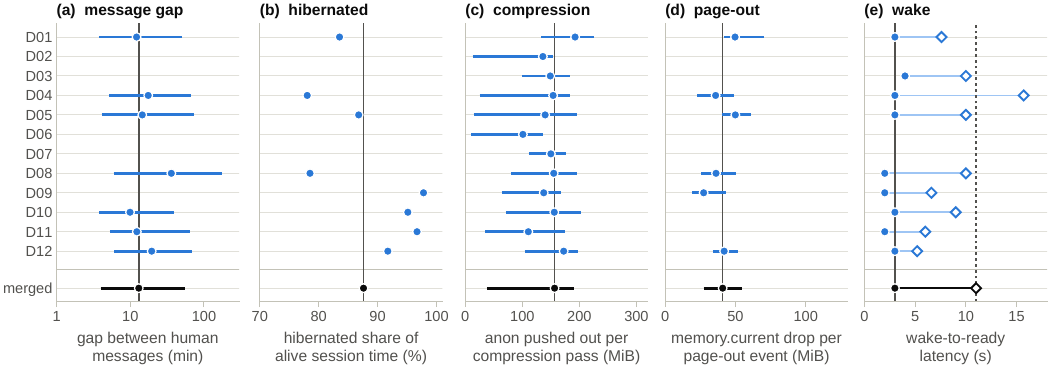}
\caption{Per-environment view, one row per environment (merged row set apart). Dot = median, bar = p25--p75, vertical line = merged value. (a) Gap between human messages (log axis; environments with $\ge$200 gaps). (b) Hibernated share of alive session time over the whole log window (time-weighted, one value per environment with $\ge$10 sessions, no interval). (c) Anonymous memory pushed out per compression pass ($\ge$5 passes). (d) \texttt{memory.current} drop per freeze-and-page-out event ($\ge$5 events). (e) Wake-to-ready latency ($\ge$30 wakes): dot = median, diamond = p90, thin line joins them (no p25--p75 bar); dotted line = merged p90.}
\label{fig:envrows}
\end{figure*}
\begin{table}[t]
\centering\footnotesize
\caption{Merged; range of per-environment medians (count of environments with $\ge$200 gaps, 10 sessions, 5 events, 30 wakes for p90, 3 sessions in a stage, 4 events at hibernation); merged without D01 (rows 1--5, 9), without D04, and for the last row without D04 or D08. Rows 1--8: logs up to November 11 (Figure~\ref{fig:replication} compares rows 6--8 with the 15 days); rows 9--10: 15-day sampler.}
\label{tab:robust}
\vspace{3pt}\setlength{\tabcolsep}{4pt}
\begin{tabular}{@{}lrrr@{}}
\toprule
 & merged & per environment & w/o \\
\midrule
gap median (min) & 13.0 & 10--36 (7) & 14.6 \\
gaps $>$ 5 min (\%) & 69.9 & 66.9--79.9 (7) & 72.7 \\
busy (\%) & 4.7 & 1.3--10.4 (7) & 4.2 \\
reclaimable (\%) & 43, 92 & 39--73, 78--97 (7) & 48, 91 \\
hibernated (\%) & 87.6 & 78.0--97.8 (8) & 89.2 \\
pass (MiB) & 156.5 & 101--192.5 (12) & 163.0 \\
page-out (MiB, \%) & 40.9, 15.7 & 27--50, 10--21 (6) & 45.0 \\
wake p50, p90 (s) & 3, 11 & 2--4, 5.2--15.7 (9) & 3, 8 \\
running, idle (MiB) & 351, 281 & 324--428, 247--316 (12, 12) & 349, 277 \\
at hibernation (MiB) & 224.5 & 216--274 (12) & 231, 226 \\
\bottomrule
\end{tabular}
\end{table}
Per-environment medians of gaps, hibernated share, compression, page-out and wake latency lie around the merged values (Figure~\ref{fig:envrows}); of the gap distributions only D08's is clearly slower (median 36 minutes, the others 9.9 to 19.5). Without D01 (64\% of message gaps) and D04 (58\% of compression passes), every value stays inside the per-environment range (Table~\ref{tab:robust}); D04 and D08 also supply 4{,}596 of the 9{,}231 hibernation events in the 15 days, and leaving either out moves the median to 231.4 or 226.0\MiB.

\paragraph{The later window (Figure~\ref{fig:replication}).} The 15 days are a later look at the same deployment and machines, not an independent replication: 134 of the 313 sessions with events (43\%) also appear in the earlier logs. Figure~\ref{fig:replication} splits the window at the pre-warm version (November 18, 04:49); the later part also holds every later change (Section~\ref{sec:stages}). Pooled over the 15 days the compression and page-out medians are within 12\% of the earlier logs (160.0 versus 156.5\MiB\ pushed out per pass; page-out \texttt{memory.current} 45.6 versus 40.9\MiB, anonymous 233.1 versus 212.9), but the page-out drop was 40.7\MiB\ before the version and 48.8 after it (19.3\% above the earlier logs), and 24.7\% of passes then pushed out nothing (18.1\% before, 19.4\% earlier). The daily compression median ranged from 61 to 192\MiB\ over the 14 full days, lowest on November 22, 18 and 19, which rank first, third and fourth by resume p90. Resumes are slower than in the earlier logs: a median 4\,s, p90 17\,s, 9.1\% taking 20\,s or more ($n=8{,}873$; earlier 3\,s, 11\,s and 4.8\%). This hides large day-to-day changes: on the full days the median was 2 to 7\,s and p90 5 to 50\,s, with long tails on November 12, 18, 19 and 22 (p90 31.4 to 50.0\,s) and short ones on November 24 and 25 (p90 5\,s). Node memory pressure (PSI \emph{some} avg60, in every sampler round) went with the tail on some days only: in six-hour bins (maximum over the two nodes) it reached 14.2, 15.5 and 12.6 on November 18, 19 and 22, all long-tail days, and stayed below 5 from November 24, 06:00; but November 12 had a long tail (p90 36.7\,s) with pressure at most 2.6, and the highest pressure of the window (19.7, early November 13) came with a p90 of 8\,s. The long days also coincide with the version, environment moves and compaction, and the short ones with the viewer rule and further moves, so we attribute the changes to none of them. Wake failures were 1.5 per 100 wakes both before and after the version (42 of 2{,}817 and 100 of 6{,}498; earlier logs 9.2), mostly resumes that did not become ready in time (125 of 142), none at the session cap.

\paragraph{Compaction wakes.} The lifecycle records carry no reason; visits that start 40 to 50 minutes after the previous sleep and end within the 5-minute idle threshold fit compaction: 81 from November 22, 19:14 on, none before (at least 2.4\% of the wakes of November 23 to 25). This is a lower bound: wakes per day rose 1.51-fold after 16:38 on November 22, and after scaling the earlier rate by that rise the positive excess 35 to 65 minutes after a sleep is 151 wakes (4.5\%; an upper figure), peaking at 44 to 45 and at 54 minutes, where 53 of 66 wakes are in D08. So compaction accounts for 2 to 5\% of wakes, and most of the rise from 542 to 782 wakes per day (November 12--21 against 23--25) has other causes. Compaction wakes are in the latency and size samples; leaving the rule's wakes out leaves the November 23--25 resume median at 3\,s and p90 at 8\,s (2{,}250 of 2{,}306 pairs).

\subsection{A second policy: freeze first}\label{sec:policy2}
\begin{figure*}[t]
\centering
\includegraphics[width=\textwidth]{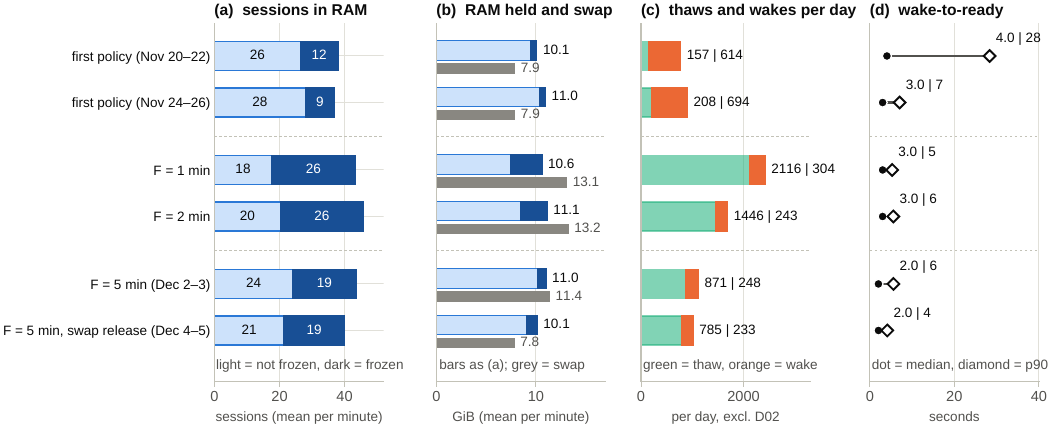}
\caption{First policy (November 20--22; November 24 to 26, 14:00) against the second (Section~\ref{sec:design}; $H=30$ minutes): $F=1$ minute, $F=2$ minutes, and $F=5$ minutes on December 2, 09:00 to 3, 21:55 (swap device non-rotational) and December 4, 08:00 to 5, 13:00 (swap copies released on thaw); without D02. (a) Sessions alive in RAM, not frozen and frozen (mean per minute). (b) RAM held by all session cgroups, not frozen and frozen; grey: swap charged to them. (c) Thaws on a command (green) $|$ wakes from hibernation (orange) per day; returns to awake sessions are not logged. (d) Wake-to-ready latency, median $|$ p90.}
\label{fig:policy}
\end{figure*}
Figure~\ref{fig:policy} compares the first policy on November 20--22 (Friday to Sunday) and November 24 to 26, 14:00 (Tuesday to Thursday, cut before D01 began freezing after 1 minute) with $F=1$ minute (to November 28, 10:54; Friday and Saturday), $F=2$ minutes (Saturday to Tuesday; D10 included, with its 23.5 hours at $F=1$ minute) and $F=5$ minutes in two windows that also differ in the swap path (Section~\ref{sec:design}): December 2, 09:00 to 3, 21:55 (Wednesday and Thursday; swap device non-rotational) and December 4, 08:00 to 5, 13:00 (Friday and Saturday; swap copies released on thaw), all with $H=30$ minutes. The hours in between are left out; they hold every node restart. Means are over minutes with both machines and all 12 environments sampled (4{,}320, 3{,}680, 1{,}324, 4{,}398, 2{,}204, 1{,}740), without windows in which upgrades thawed all frozen sessions. D02's users left after November 26 (D02 held 2.7\GiB\ on November 20--22, almost nothing later), so D02 is left out throughout.

\begin{figure*}[t]
\centering
\includegraphics[width=\textwidth]{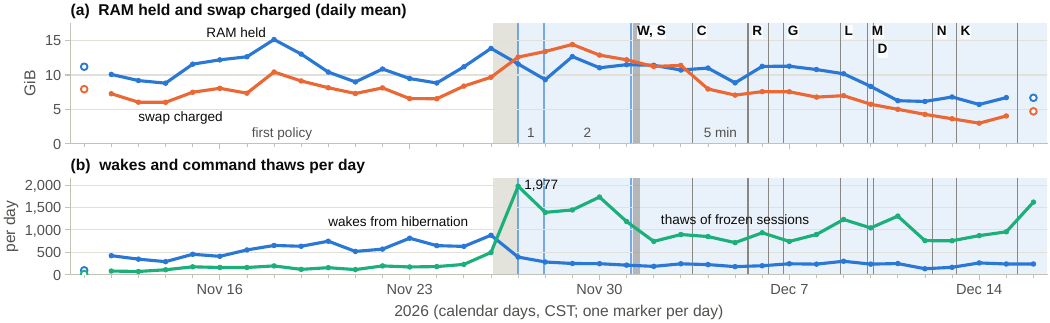}
\caption{Daily, November 11 to December 16, without D02 (definitions of Figure~\ref{fig:policy}). (a) Mean RAM held by all session cgroups and swap charged to them. (b) Wakes from hibernation and thaws of frozen sessions on a command (not comparable across policies: the first froze only sessions with a background task). Grey band: rollout (November 26, 14:00 to 27, 11:50); blue: second policy, freezing after $F=1$, 2, then 5 minutes (numbers at the foot). Grey lines: W fixed wait removed, read-back before delivery (December 1, 17:40); S swap devices non-rotational (December 1; W and S shaded); C swap copies released on thaw (December 3); R repack at freeze (December 5), node batch read (December 6); G cached-slot release, targeted rewrite, guard, idle compression off (December 7); L large-image rewrite (December 9); M D12's large session restarted by hand, D eight of D01's long-running sessions replaced (December 10); N follow-up and pre-sleep rounds (December 12, 18:50; December 15, 21:42); K node A's unplanned host crash (December 13). Hollow points: partial days (November 11; RAM and swap on December 16, to 07:59), not joined.}
\label{fig:policydays}
\end{figure*}
\paragraph{Memory: more sessions in RAM, RAM held did not fall.} Frozen sessions no longer hibernate after 5 minutes, so more stayed in RAM: a mean 37.0 on November 24--26 (38.0 on November 20--22) against 43.3 at $F=1$ minute and 45.8 at $F=2$ minutes, of which 25\% (30\%) against 60\% and 56\% were frozen (Figure~\ref{fig:policy}(a)). RAM held by all session cgroups did not fall: 10.1 and 11.0\GiB\ under the first policy, 10.6 and 11.1\GiB\ under the second (b). Swap charged to sessions rose from 7.9 to 13.1 and 13.2\GiB. The second policy put about 5\GiB\ more on swap without lowering RAM. At $F=5$ minutes 43.5 and 40.0 sessions were in RAM, 45\% and 47\% of them frozen, and they held 11.0 and 10.1\GiB: frozen ones 0.88 and 1.02\GiB, unfrozen ones 10.1 and 9.1, as fewer sessions were frozen, and later. Swap charged fell to 11.4 and 7.8\GiB; the second drop comes with the release of swap copies and with D04's cap on awake sessions' swap (without D04: 10.6, 7.4 and 5.1\GiB), so we do not credit it to $F$. Day by day (Figure~\ref{fig:policydays}(a)) RAM held stayed near 11\GiB\ through December 8 while swap peaked on November 29 and fell after swap copies were released on thaw. RAM held fell from December 9, to 6.2\GiB\ on December 11--14; long sessions were restarted on December 10 (Section~\ref{sec:repack}), D07's sessions ended and more kinds of idle sessions were frozen from December 10 (operator's account), which we cannot separate. Swap kept falling, from 7.0\GiB\ on December 9 to 3.0\GiB\ on December 14, through the crash that restarted every node A session on December 13; it was 4.0\GiB\ on December 15 (55.0 sessions alive against 45.9; RAM held 6.7 against 5.7\GiB); on December 16 command thaws rose to 1{,}622 against 959 (D04: 678 against 363) and swap to 4.7\GiB\ (to 07:59); from December 12, 18:50 the manager sent stopped sessions follow-up messages, and from December 15, 21:42 asked each session for one more short round before it sleeps (from December 16, 10:39 also right after work, at most every 20 minutes), so thaws and wakes from then are not comparable with earlier days (operator's account). Over a later week with the same $F$ and $H$ (December 9, 09:07 to 16, 07:59) sessions held a mean 7.0\GiB\ and 4.5\GiB\ of swap, against 10.5 and 7.1 from December 8, 08:37. We claim no memory saving for the second policy.

\paragraph{Why frozen sessions hold more.} A frozen session held a median 54.0\MiB\ at $F=2$ minutes (152 sessions) against 36.5 and 32.6\MiB\ before: page-out lags the freeze (median 53\,s after it, 34\,s before).

\paragraph{User side: fewer resumes, more thaws.} Wakes from hibernation fell from 694 per day on November 24--26 (614 on November 20--22) to 304 at $F=1$ minute and 243 at $F=2$ minutes, while thaws on a command rose from 208 to 2{,}116 and 1{,}446 per day ((c)): returns that needed a state change rose from 902 to 1{,}690 per day, and wakes fell from 77\% of them to 14\%. Day by day (Figure~\ref{fig:policydays}(b)) wakes were at most 301 on every full day of the second policy from November 28 to December 9, below all but one full day of the first (292 on November 14); the means were 551 and 235 a day (November 12--25 and November 28 to December 9). At $F=5$ minutes wakes stayed at 248 and 233 per day and command thaws fell to 871 and 785. A wake was no faster: a median 3.0\,s on November 24--26 and after, p90 7.1 and 5.6\,s ((d); p90 28\,s on November 20--22), and 2.0\,s at $F=5$ minutes (p90 5.6 and 4.1\,s; $n=361$ and 281).

\begin{figure*}[t]
\centering
\includegraphics[width=\textwidth]{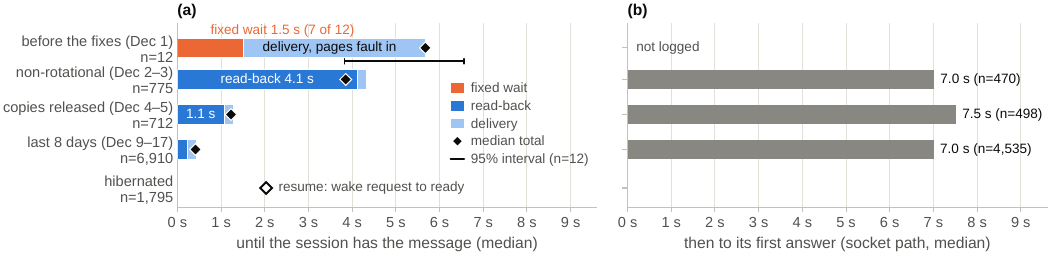}
\caption{Where the seconds go when a message reaches a frozen session: medians over the managers' timed deliveries, without D02; $n$ in the row labels. Rows: before the fixes (December 1, 16:24 to 17:37; two environments; illustrative), the two $F=5$ minute windows apart (December 2--3, swap device non-rotational; December 4--5, swap copies released on thaw) and the last eight days (from December 9, 09:07). (a) Until the session has the message: fixed wait (1.5\,s in 7 of the 12 deliveries before, 0.5\,s or none in the last 5); read-back before delivery (none before the fixes: pages faulted in during delivery); delivery. Lock and thaw (medians 0 and 8--9\,ms) are too thin to see. Diamond: median total (not a sum of segment medians), with its 95\% interval (3rd and 10th of 12) in the first row; open diamond: resume of a hibernated session, wake request to ready (December 9--17; another clock). (b) Then to the first answer (socket path only, one of three; includes the model's time; $n$ at the bars).}
\label{fig:wakepath}
\end{figure*}
\paragraph{Waiting on return, before and after the swap fixes.} We measured the wait from a message's arrival to the start of the next turn by the session's state (state changes are seen a median 1.1\,s late, p90 5.4\,s); for hibernated sessions it runs from the wake request, as arrival is not logged, so it is if anything understated; viewer pre-wakes are left out. To December 1, pooled over human and session-to-session messages, the median was 1.2\,s awake and idle (p90 2.4\,s; $n=3{,}778$), 4.1\,s hibernated (p90 7.2\,s; $n=538$) and 5.6\,s frozen (p90 14.2\,s; $n=2{,}429$); 96\% of the frozen and 97\% of the hibernated came from other sessions. (These cells and the 6.1\,s price of Table~\ref{tab:replay} are the first run's, $F=1$ and 2 minutes pooled; the $F=2$ cells below were recomputed from the collector files as they stand, with about 5\% fewer frozen returns at the same median, 5.9\,s.) Human-typed messages alone waited 1.4\,s awake ($n=784$), 3.8\,s frozen (95\% CI 3.5--4.5; $n=100$) and 3.6\,s hibernated (3.3--4.3; $n=17$). So a return to a frozen session was no faster than a resume. The swap path is the likely reason: in the managers' timing logs (from December 1) the cgroup thaw itself takes a median 9\,ms (p90 20\,ms; $n=3{,}161$), but reading the swapped pages back took a median 4.4\,s on node A with the rotational device (53\,MB/s per read-back; 41\% stopped at the 5\,s limit; $n=64$, the standard 8-thread reader; rows with 1 or 32 threads, 195 over the whole period, are left out) and 3.5\,s once it was non-rotational (86\,MB/s, 1.6 times faster; $n=1{,}060$). After swap copies were released on thaw it took 1.0\,s (322\,MB/s; 0.1\% at the limit; $n=783$), and arrival to the message's record in the transcript on node A fell from 5.3 to 3.4 and 1.1\,s at the median, most of it read-back (a median 0.20\,s remains; Figure~\ref{fig:wakepath} has all environments). On D04 (node B) read-back stayed slow, at least 5.0\,s while non-rotational and 2.6\,s after the release, until its own changes of December 4 (Section~\ref{sec:design}), after which it took 1.3\,s ($n=251$).

\paragraph{Frozen against hibernated after the fixes.} By the turn-start measure a frozen session waited a median 5.9\,s at $F=2$ minutes (95\% CI 5.7--6.1; $n=1{,}631$), 5.1\,s in the first $F=5$ window (4.6--5.5; $n=347$; hibernated 3.6\,s) and 2.4\,s in the second (2.2--2.5; $n=299$; hibernated 3.6\,s, $n=129$). Where the fixes held (node A, and D04 from December 4, 18:00; a subset we chose after seeing where read-back had become fast) a frozen session waited 2.0\,s (1.8--2.2; p90 3.3\,s; $n=197$), a hibernated session 3.4\,s (3.3--3.6; $n=111$) and an awake one 1.1\,s ($n=903$). So after the fixes a return to a frozen session waits less than a resume on node A (2.1 against 3.2\,s; $n=124$ and 57) and on D04 from 18:00 (1.8 against 3.8\,s; $n=73$ and 54). It is not shown for D04 earlier that day (frozen 5.2\,s; $n=92$), for D07 and the rest of node B (under 20 frozen returns each), or for human-typed messages alone (12 and 11 to frozen sessions in the two windows). Over all of node B in the second window a frozen return cost a mean 4.4\,s more than an awake session (95\% CI 3.3--5.7; $n=175$) and a resume 4.9\,s (3.3--7.5; $n=72$): no difference we can show. The comparison is also between different kinds of returns: of the 197 frozen returns where the fixes held, 146 came within 10 minutes of the freeze and one after more than 30, hibernated ones by construction after at least 30 minutes; the intervals treat every message as independent although a few sessions send many, we did not cluster by session, and the cost of a thaw after a long freeze (relevant for $H=60$ minutes) is not observed. On node A the frozen-minus-awake gap (median 0.96\,s) matches the managers' own arrival-to-transcript time (1.1\,s). A thaw still costs a wait: a mean 1.23\,s more than an awake session (0.87--1.86) where the fixes held, 2.99\,s over all environments of the second window (2.29--3.80; $n=299$) and 4.42\,s on node B, against 6.68\,s at $F=2$ minutes; a resume cost 2.64, 3.70 and 4.93\,s more. None of these returns carried the fixed 1.5\,s wait (Section~\ref{sec:design}).

\paragraph{Where the seconds go, through the last eight days.} The managers' timing logs split each delivery to a frozen session, in all environments, into segments (Figure~\ref{fig:wakepath}). The session had the message after a median 5.7\,s before the fixes (12 deliveries in 73 minutes, two environments; 95\% interval of the median 3.8--6.6\,s), 3.9\,s with the non-rotational device ($n=775$; read-back 4.11\,s), 1.2\,s once swap copies were released on thaw ($n=712$; read-back 1.07\,s) and 413\,ms in the eight days from December 9, 09:07 ($n=6{,}910$; read-back 217\,ms), while a hibernated session took a median 2.0\,s from wake request to ready ($n=1{,}795$; another clock). The delivery paths differ in cost, but on the socket path alone the medians fell the same way: 6.6\,s ($n=6$), 3.9 ($n=479$), 1.3 ($n=505$) and 0.45\,s ($n=4{,}581$). The first answer came a median 7.0, 7.5 and 7.0\,s later, so by the last eight days the thaw was a small part of a frozen session's wait.

\paragraph{Wasted freezes.} Freezes per day rose from 484 on November 24--26 to 3{,}090 at $F=1$ and 2{,}312 at $F=2$ minutes, and the share of command thaws within 60\,s of their freeze from 6.1\% to 30.6\% and 24.1\%. At $F=5$ minutes freezes fell by 33\% and 44\% (1{,}547 and 1{,}303 per day) and command thaws by 40\% and 46\%, and the wasted share to 13.6\% and 15.1\% (7.7\% and 9.1\% of freezes), still above the first policy's.

\begin{table}[t]
\centering
\caption{Replay of the activity log under other thresholds (83.5 hours, November 27, 12:32 to December 1), per day. Wasted: freezes touched within 60\,s. Wait (hours per day): every thaw and wake, background completions included, at the mean extra wait over an awake session before the swap fixes (frozen 6.1\,s, hibernated 3.65\,s; $F=1$ and 2 minutes pooled) and after them: where they held (1.23 and 2.64\,s) and over all environments of the second window (2.99 and 3.70\,s). Kept out: mean GiB in the model, which disagrees with the sampler (text). Wakes per day do not depend on $F$ in the model. Bold: in use since December 1.}
\label{tab:replay}
\vspace{3pt}
{\footnotesize\setlength{\tabcolsep}{2.8pt}
\begin{tabular}{@{}llrrrrrrr@{}}
\toprule
$F$ & $H$ & freezes & wasted & wakes & \multicolumn{3}{c}{wait (hours/day)} & kept out \\
\cmidrule(lr){6-8}
 & & /day & \% & /day & before & held & all & GiB \\
\midrule
60\,s & 30\,min & 2680 & 14 & 223 & 4.33 & 0.99 & 2.24 & 25.1 \\
120\,s & 5\,min & 2302 & 15 & 780 & 3.31 & 1.08 & 2.04 & 24.9 \\
120\,s & 30\,min & 2302 & 15 & 223 & 3.69 & 0.86 & 1.93 & 24.3 \\
\textbf{300\,s} & \textbf{30\,min} & 1496 & 10 & 223 & 2.33 & 0.59 & 1.26 & 22.7 \\
\bottomrule
\end{tabular}}

\end{table}
\paragraph{Choosing $F$ and $H$: a replay (Table~\ref{tab:replay}).} We replayed the activity log (idle intervals and touches per session, background work included) under other thresholds, with a memory model (awake: sampled size, a median 478 to 543\MiB\ per day with swap; frozen: its unswapped part; hibernated: nothing) and our measured extra waits as costs. Against the live setting's counts on November 29 and 30 it gives 0.91 to 1.10 of freezes, hibernations and wakes, 0.83 to 0.85 of thaws, but 0.63 to 0.75 of wasted freezes: it is kind to short $F$. The model's memory column disagrees with the sampler: it credits freezing with keeping most of 22.5\GiB\ out, while freezing every idle session left sampled RAM flat; we use it only to rank settings. Nor does the replay single out $F=2$ minutes: $F=300$\,s waits 37\% less (2.3 against 3.7 hours per day) and wastes fewer freezes (10\% against 15\%) for 7\% less kept out. We then ran $F=300$\,s and tested the prediction on the two windows (measured without D02; the replay covers all environments): freezes were 1.03 and 0.87 of the predicted 1{,}496 per day, thaws on any touch 1.02 and 0.88 of 1{,}240, freezes touched within 60\,s 9.8\% and 10.4\% against 9.9\%, hibernations 265 and 238 completed against 275 per day (315 and 238 started; in the first window about 50 a day backed off), and wakes 248 and 233 against 223. At the post-fix waits $F=300$\,s still waits least of the settings in the table, 0.59 hours per day at the prices where the fixes held and 1.26 at the prices over all environments (0.86 and 1.93 at $F=120$\,s); the ranking does not change under either pair or under node B's (4.4 and 4.9\,s). $H=5$ minutes waits more than $H=30$ under all three, by 1.08 against 0.86 hours at $F=120$\,s at the first prices and by little at the second (2.04 against 1.93), as a resume now costs more than a thaw.

\subsection{Read-back speed tracks where the image lies on swap}\label{sec:repack}
The verdict here changed repeatedly over four days, so we tag the evidence. \emph{Ours}: the managers' logs and, from December 6, 21:52, our snapshots on the nodes. \emph{Series}: a sampler on both nodes that since December 3 reads, every 10 minutes, the kernel's count of entirely free swap clusters (of 512 slots, 2\MiB; \emph{free clusters}; per the operator, up to about 1{,}000 too high before December 7, 07:50). \emph{Operator}: single runs (raw output); \emph{operator's account}: claims without raw data.

\paragraph{Two verdicts from indirect evidence.} After the swap fixes, single read-backs stayed slow. On the untested guess that frozen images lie scattered on the swap device we built \emph{repack at freeze} (read a session's swapped pages back before its freeze, so the page-out writes them as one batch). Over its first night node A read back at 337\,MB/s against 360 the night before ($n=151$, 138), and on December 6, 09:06 we turned it off and called the hypothesis rejected. The night did test repack as built, and it did not help; it could not test the hypothesis (of 443 decisions 88\% found less than 32\,MB on swap), and no test had looked at where the pages lay. A later, window-by-window comparison found that in none with 4{,}000 free clusters or more did read-backs after a repack beat those after another decision.

\paragraph{Measuring the layout.} \texttt{/proc/\textit{pid}/pagemap} gives each swapped page's slot on the swap device. We sort an image's slots and take maximal runs of consecutive slots; \emph{run size} is the image's mean run. From December 6, 21:52 to 7, 06:54 we took a snapshot every 20 minutes on both nodes of every frozen session with at least 20\,MB on swap, with its last page-out's time and kind.

\paragraph{The prospective test (ours).} Each standard read-back (at least 100\,MB, eight threads, D02 left out) that started after the first snapshot was paired with the latest earlier snapshot of the same session; pairs with another read-back (176) or a repack (4) of the session in between were dropped. Of 388 read-backs, 362 had an earlier snapshot and 182 pairs remain, 87 on node A (20 sessions) and 95 on node B (18). Images with longer runs were read faster (Table~\ref{tab:layout}): Spearman 0.59 (95\% CI by session bootstrap 0.47 to 0.69), node A 0.40 (0.16 to 0.59), node B 0.67 (0.48 to 0.82). Limits: on node B run size and its restart (23:32, below) are one variable, as all 18 of its pairs before the restart were scattered (under 256\,KB) and 71 of the 77 after it had 1\,MB or more; and of the 18 pairs where the node's batch read was not used, 17 were scattered and they hold all 6 reads of 5\,s or more. Node A, with 9 scattered pairs, does not replicate it between sessions (20 medians, Spearman $-0.08$). The test is one night, observational, and does not separate the layout from what produced it.

\begin{table}[t]
\centering\footnotesize
\caption{The prospective test: standard read-backs paired with the latest earlier layout snapshot of the same session (December 6, 21:52 to 7, 06:54), by the image's mean run of consecutive swap slots. Median time (s) and speed; $\ge$5\,s: reads of 5\,s or more (none on node A).}
\label{tab:layout}
\setlength{\tabcolsep}{3.2pt}
\begin{tabular}{@{}lrrrrrrr@{}}
\toprule
 & \multicolumn{3}{c}{Node A} & \multicolumn{4}{c}{Node B}\\
\cmidrule(lr){2-4}\cmidrule(l){5-8}
Mean run & $n$ & s & MB/s & $n$ & s & MB/s & $\ge$5\,s\\
\midrule
under 64\,KB & 3 & 1.06 & 378 & 10 & 3.21 & 85 & 4\\
64--256\,KB & 6 & 0.76 & 465 & 9 & 3.37 & 132 & 2\\
256\,KB--1\,MB & 27 & 0.62 & 609 & 5 & 1.03 & 289 & 0\\
1\,MB or more & 51 & 0.46 & 726 & 71 & 0.41 & 805 & 0\\
\bottomrule
\end{tabular}
\end{table}

\paragraph{The controlled runs (operator).} In a \emph{batch} read the node service issues \texttt{process\_madvise(MADV\_WILLNEED)} over the swapped ranges, which the kernel submits in large requests; the manager's own read uses eight threads reading \texttt{/proc/\textit{pid}/mem}. On six D01 images on node A, with the same on-disk data, the eight threads read at a median 415\,MB/s and the batch read at 1{,}038, faster on 6 of 6 images by 1.55 to 2.84 times (median 2.45). Rewriting one 312\,MB image as one batch turned 6{,}053 runs of 52\,KB into 155 runs of 2{,}060\,KB, and its batch read-back from 1.65\,s (189\,MB/s) into 0.35\,s (882\,MB/s), the delay between the write and the read-back is not recorded (caching below the guest is not excluded).

\begin{figure}[t]
\centering
\includegraphics[width=\columnwidth]{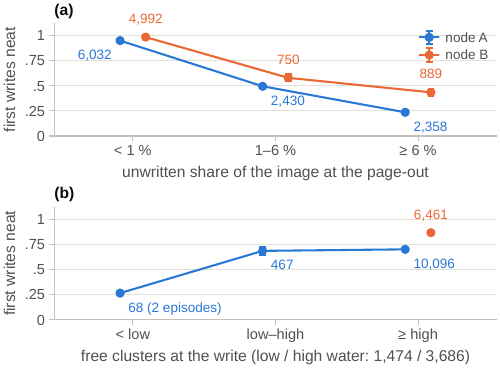}
\caption{Why a page-out comes out scattered. Share of first writes of 64\MiB\ or more (all environments, December 7 to 16) that are \emph{neat}: the image's mean run of consecutive swap slots is 256\,KB or more. Numbers: page-outs; bars: Wilson 95\% intervals (too narrow: page-outs of one environment are correlated); none for node A below low water, whose 68 page-outs all fall in two episodes on December 7 (about 12:00 and 19:00--21:00). (a) By the share of the image not written at the page-out. (b) By entirely free 2\MiB\ swap clusters at the write, against the guard's low- and high-water marks (12\% and 30\% free: 1{,}474 and 3{,}686 clusters), from December 7, 07:50 (corrected series); node B was always above high water.}
\label{fig:layoutcause}
\end{figure}
\paragraph{What makes a layout.} By the operator's measurement (we hold summary figures), an image is written contiguously only if, at the write, entirely free clusters are available \emph{and} every page gets a new slot. \emph{Free clusters (ours and series).} Of the 244 page-outs in the snapshots, the 24 written at fewer than 100 free clusters, all on node B before its restart, were all scattered (a median 60\,KB per run), against 8\% of the 184 at 4{,}000 or more; on node B this is not separated from its restart. \emph{Stale slots (operator).} A page that was swapped out before, read back while the session was awake and still holds its old slot as a swap-cache copy gets no new slot from \texttt{MADV\_PAGEOUT}: it goes back to its old, scattered slot. In 8 minutes of kernel tracing of slot allocation, the node service's 379{,}000 allocations were almost all consecutive (about 1{,}965\,KB per stretch), so the scatter is the part not reallocated; over 114 page-outs, images with under 1\% not written at the page-out were about 90\% neat (256\,KB or more per run) and those with 6\% or more 0 of 47 (Spearman $-0.87$); a QEMU guest reproduced it. \emph{Ours} (Figure~\ref{fig:layoutcause}): with the share not written estimated from kernel counters (1 minus pages written to swap over anonymous memory), first writes of 64\MiB\ or more from December 7 to 16 ($n=10{,}820$ on node A, 6{,}631 on node B) were neat for 95\% and 98\% of those with under 1\% not written and for 24\% and 43\% of those with 6\% or more; free clusters mattered only in the two episodes on December 7, about 12:00 and 19:00--21:00, in which node A fell below the low-water mark of the guard added that day (12\% of clusters free; $n=68$, 26\% neat, 12 of 33 even of those with under 1\% not written, against 70\% above high water); the guard kept both nodes above it afterwards, and node B never fell below it. The direction reproduces, the strength does not, and as the share compressed into zswap predicted run size on node B almost as well on December 7, our counters cannot tell a stale slot in the swap cache from a page written back to its old slot.

\begin{figure}[t]
\centering
\includegraphics[width=\columnwidth]{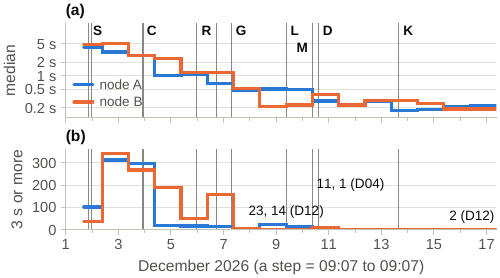}
\caption{Read-backs of 100\,MB or more (D02 left out) per day from 09:07, by node: (a) median time; (b) number of 3\,s or more, with their environment after December 7. Lines: as in Figure~\ref{fig:policydays}. Not marked: same-second wakes from December 10, 20:05. December 1 from 16:21 (first log row).}
\label{fig:week}
\end{figure}
\paragraph{December 7 to 17 (Figure~\ref{fig:week}).} \emph{Operator's account}: from 07:02 on December 7 the node service released, every 15 minutes, swap slots that held only a cached copy; the rewrite after a page-out was narrowed to pages in short runs; a guard rewrites frozen images below 12\% free clusters until 30\% are free; and idle compression was turned off (Section~\ref{sec:design}). From December 9, 09:07 (node A) and 09:10 (node B) images of 600\,MB or more whose page-out averaged under 1{,}024\,KB per run are rewritten (before: 256\,KB for all). \emph{Ours}: on December 7 (00:00 to 21:20) first writes were neat for 46\% of node A's 669 page-outs and 80\% of node B's 432, but with rewrites 89\% (593) and 98\% (425) of the images were neat before the next wake, and from December 8 at least 99\% on each node and day. Against December 8, 08:37 to the release, the eight days after it (to December 17) read back faster on node A, a median 234 against 518.5\,ms ($n=5{,}450$ and 644; $-284.5$\,ms, 95\% CI by session bootstrap $-450$ to $-143$; without D12 $-180$, $-236$ to $-60$), but on smaller images (148 against 387\,MB), and no faster per MB read back (a median 743 against 672\,MB/s; without D12 718 against 788). The images also shrank by restarts: D12's session (below) and, on December 10, 14:28 to 14:40, eight of D01's sessions, 48 to 207 hours old, each replaced by a new one within three minutes (ours: sampler; D01's read-backs went from a median 338\,MB and 467\,ms to 129 and 194), and the new rule rewrote 138 of node A's images in those eight days. Node B did not change (225 against 216.5\,ms; $+8.5$, $-176$ to 84). Read-backs of 3\,s or more were all D12's on node A (23 before, 16 after) and all D04's on node B (0 and 12). D12's came from its one large session (35 of 37 before its restart; a median 1.2\,GB) and tracked the size read (Spearman 0.78, $n=243$, to the release); D12's read-backs went from a median 483 to 180\,MB when it was restarted by hand on December 10, 09:17 (operator's account), and node A then had no read-back of 3\,s or more until two of D12's in one second on December 17, 03:00 (2 of 4{,}760; 4.7 and 4.8\,s; 424\,MB from that session, restarted twice since, and 192 from another; neither ran the node's batch read, as 76 of node A's 5{,}450 read-backs in the window did not, 74 of them on December 9 and 10, and 16 of those 76 took 3\,s or more against none of the 5{,}374 that did; the 424\,MB image had been paged out 6\,s before); between the release and the restart, node A's median did not differ from before ($-14$\,ms; $-292$ to 202). Of node B's 12, 11 fell between December 10, 20:27 and 11, 00:50, when several sessions were woken in the same second (operator's account); 10 had waited 1.6 to 3.1\,s in the node service's queue. An unplanned host kernel crash on December 13 (ours: boot log) restarted every session on node A (none of the 24 at 16:36 predated it; D02 left out); no read-back of 400\,MB or more followed until December 16, 11:11 (then 75 of 2{,}517 to December 17, 09:07, from three sessions, 46 of them D12's, 38 from its once-large session; 515 of 2{,}243 from D12's restart to the crash): 1.9\% of the rest of December 16 and 18\% of December 17, 00:00 to 09:07 (a median 194 and 254\,ms), against 23\% (259\,ms) from D12's restart to the crash; that session's largest image went from 212\,MB on December 14 to 470 on December 17. Over the whole span node A, with a fresh swap device, read back in a median 197\,ms; without D12 it did not differ from D12's restart to the crash ($-10$\,ms; $-30$ to 16). These windows, with a restart by hand, a crash and further releases between them (one, on December 10, let the node's batch read of images over 600\MiB\ run up to 4 instead of 2\,s; operator's account) do not isolate any single change.

\subsection{Pitfalls}\label{sec:pitfalls}
\paragraph{\texttt{memory.current} versus anon.} After a page-out to disk the pages are clean swap cache, so \texttt{memory.current} does not fall until they are reclaimed; anonymous RSS drops immediately when pages are unmapped, whether or not they were freed. We judge success by \texttt{memory.current} and swap cache, and run \texttt{memory.reclaim} after page-out.

\paragraph{A zswap write-back configuration trap.} On the 6.8 kernel we run, we observed that whether a cgroup's pages may be written back from zswap depends on write-back settings along the ancestor chain, and that a new cgroup starts with write-back enabled. When a parent has it disabled, the child's pages end up as dirty swap cache and \texttt{memory.reclaim} returns \texttt{EAGAIN}: the page-out looks successful (RSS drops, swap use rises) but nothing is freed. We did not trace it to a kernel commit and it may be intended semantics, so we call it a configuration trap, not an OS flaw. Our fix keeps write-back on at the slice and above and gates it at the scope (Section~\ref{sec:design}).

\paragraph{Compression looks larger than it is, and empty scopes vanish.} Judged by \texttt{memory.current}, a pass seems to release 1.51 to 2.21 times what it does (the factor depends on the pairing rule), because part of the drop is page cache, which was reclaimable anyway (Section~\ref{sec:stages}). A scope that becomes empty while its main process is frozen is collected by systemd; a placeholder process prevents this.

\paragraph{Freezing stops more than the heap.} Single runs in an isolated setup: a frozen agent's own timer (a monitor's 2-minute expiry) did not fire while frozen and fired about 60\,ms after the thaw ($n=1$); output written to a frozen reader is lost unless output thaws it (of about 14 lines, the 2 written before the freeze arrived; $n=1$); and \texttt{SIGSTOP} cannot hold a direct child of the terminal multiplexer, which re-sends \texttt{SIGCONT} within milliseconds (first attempt; a wrapper outside it held).

\paragraph{A swap device that looks rotational.} A virtio-blk disk is reported as rotational by default, and so was our swap device. The kernel then allocates swap slots so that, with swap copies kept after read-back, a frozen session's pages scatter: read-back ran at a median 53\,MB/s on node A ($n=64$; Section~\ref{sec:policy2}). Marking the device non-rotational raised that about 1.6-fold; 27\% of read-backs on node A and 52\% on D04 still stopped at the 5\,s limit. On node A, releasing the swap copies on thaw is what held: 322\,MB/s, with a median of 0.9 to 1.3\,s in every 6-hour bin since. Free swap clusters and stale slots matter too (Section~\ref{sec:repack}).

\section{Related Work}
\paragraph{Closest work.} TenonAgent~\cite{tenon} releases an idle agent sandbox at an action boundary under host-memory pressure and rebuilds it from a durable record, but only if no background process or shell state must survive (otherwise it stays resident); the controller holding the conversation stays up. We let the whole agent process exit while it awaits a human, and freeze and page out where it stays resident. Android's cached-apps freezer suspends cached apps' processes and its low-memory daemon kills the least important ones under pressure~\cite{androidfreezer}; both go by app importance, not by what it awaits.

Marvin~\cite{marvin}, nearest in spirit, co-designs the Android runtime and the OS to write cold objects to storage ahead of time and swap background apps instead of killing them. A coding-agent session already has a durable log, the transcript, so its process can \emph{exit} and be rebuilt; there is no heap to swap. Marvin measures an app restart as 4--27x slower than reading its memory image back, so this is a bet on resume cost, a few seconds for us (Section~\ref{sec:exp}).

\paragraph{Agent workload characterization.} AgentCgroup~\cite{agentcgroup} characterizes OS resource use of sandboxed coding agents and limits it with cgroups; TraceLab~\cite{tracelab}, the Copilot-trace study~\cite{copilot} and Chang et al.~\cite{agentsysbench} characterize agentic workloads for LLM serving, and the last two also see sessions idle for minutes between turns. We measure idleness on the client side and act on it in host memory. DSec~\cite{dsec}, sandbox infrastructure for agentic training, freezes whole containers of preempted jobs and calls \texttt{memory.reclaim}; we freeze only the main process, on the agent's state.

\paragraph{Memory offloading.} TMO~\cite{tmo} drives proactive reclaim into zswap or SSD from kernel pressure-stall information (20--32\% of memory saved at Meta); software-defined far memory~\cite{sdfm} compresses pages not accessed for a threshold age (on average about 20\% of cold memory held compressed at Google). Our compression and page-out use an agent-level signal instead, and our data suggest they kept far less out of RAM than hibernation (Section~\ref{sec:reclaim}).

\section{Discussion and Limitations}
\label{sec:disc}
\paragraph{What should change.} For the OS: let a process tree declare that its main process is parked and on what. One form is a per-cgroup attribute \texttt{parked} $\in$ \{\texttt{external}, \texttt{child:}\emph{pidfd}, \texttt{none}\}, set by the agent runtime (\texttt{external}: awaiting a human or another session). The kernel could then reclaim parked cgroups first and freeze everything outside the named child, and a lifecycle manager could read the attribute instead of reconstructing it as in Section~\ref{sec:design}. For the agent runtime: keep the transcript as the durable state, expose a registry of background tasks and timers, and make resume fast: a wake of a few seconds is the policy's price. A counter-argument is that RAM is cheap; we give no cost argument.

\paragraph{No clean comparison.} Compression, freezing and page-out shipped within about 8 hours on November 7, while environments joined, memory limits changed, the hibernation threshold went from at least 70 to 10 and then to 5 minutes, and software versions changed. Before/after statements cannot be attributed to one mechanism: the threshold change affects the hibernated share and wake counts; the staggered rollout affects mechanism counts and per-hour rates. In the 15 days the implementation (message delivery, the coordinator's memory use, the versions and switches of Section~\ref{sec:stages}), the machines and the placement of environments (seven moves) changed too, so differences from the earlier logs, and between parts of the window, are not attributable either.

\paragraph{Twelve environments, shared machines.} The environments share machines and one session manager, so quantiles are descriptive. Observation windows differ, so long gaps are censored for the newer environments. The human-message classifier was tuned on one environment and checked for the others only by per-kind counts and timing shape; human input may be undercounted in two environments (D04, D08; without them the median gap is 747\,s and 69.2\% exceed 5 minutes). About 1\% of gaps are counted twice (a resumed session's file replays earlier messages), gaps include the previous turn's generation time, and amounts reported by the session manager were not independently verified.

\paragraph{15 days of stage sampling.} The sampler covers 360.1 hours of one deployment, 312 sessions in 12 environments. The days are not stationary (Figure~\ref{fig:days}) and the deployment changed within the window (Section~\ref{sec:stages}), so stage sizes are averages over a changing system. Event logs have the gaps of Section~\ref{sec:stages}: D04's compression and freeze counts for November 12 and 13 are lower bounds, and one quiet manager-log stretch (D05, 11 hours) may be a gap. The CPU threshold between running and idle is fitted to the data, ``running'' includes background-task CPU, the state rule counts the kernel's own reclaim near the memory limit as compression, and read-back beyond 5 minutes covers only sessions that stayed awake and idle.

\paragraph{The second policy.} Its 6.8 days differ from the first policy's 5.6 in weekdays, users and load. $F=5$ minutes came together with the swap fixes, D04 and D07 ran their own settings, and node B's swap device was doubled, so no difference is attributable to one change. After the fixes, human-typed returns and node-B environments other than D04 are too few to measure, and thaw timing is logged only from December 1; returns to awake sessions are not logged. The replay is a model that undercounted wasted freezes at short $F$, whose memory does not match the sampler and whose wait depends on the assumed thaw cost.

\section{Conclusion}
A coding-agent session is rarely busy and its state is a transcript, so we argue that its memory should be managed at the agent lifecycle layer: detect what a parked main process awaits; hibernate the session if a human, freeze only the main process if its own background task. Over 15 days of sampling in 12 environments, hibernation, freezing with page-out and compression together kept an estimated 74.8 to 83.6\% of the memory that sessions would otherwise have held out of RAM, almost all of it through hibernation (about 59\% if only sessions asleep for less than a day are counted); this is a count-times-size estimate, not a measurement. A second policy, freeze first and hibernate after 30 minutes, replaced most resumes with thaws (243 against 694 wakes per day) without lowering the RAM sessions held. A thaw was at first no faster than a resume (pooled median 5.6 against 4.1\,s, mostly from other sessions; human messages 3.8 against 3.6\,s), consistent with slow swap read-back; after the swap fixes it was faster where read-back held (2.0 against 3.4\,s), but only 2.4 against 3.6\,s over all of the December 4--5 window, and freezing after 5 rather than 2 minutes cut freezes by 33 to 44\%, again without lowering RAM held. In single runs on real sessions, reading frozen images back in large batches was a median 1.5 to 2.5 times faster, and in production read-back speed tracked how contiguously an image lay on swap (one night, observational). The OS and runtime should expose that state (Section~\ref{sec:disc}). The results are observational. AI tools (Claude) assisted with scripts, figures and text; the first author verified all numbers and references.\par

\bibliographystyle{plain}
{\footnotesize\bibliography{refs}}

\begin{thebibliography}{10}

\bibitem{androidfreezer}
{Android Open Source Project}.
\newblock Cached apps freezer and {lmkd}.
\newblock \url{https://source.android.com/docs/core/perf/cached-apps-freezer}
  and \url{https://source.android.com/docs/core/perf/lmkd}, 2026.
\newblock Accessed November 2026.

\bibitem{agentsysbench}
Chaokun Chang, Yukun Zhou, Kaihua Fu, Dakai An, Tianyu Feng, Hanfeng Lu, Sheng
  Yao, Pu~Guo, Yinghao Yu, Yizhou Shan, Bo~Li, Binhang Yuan, and Wei Wang.
\newblock From {LLM} inference to agentic workloads: Characterization and
  implications for serving systems, 2026.
\newblock arXiv:2608.15127.

\bibitem{dsec}
Jialiang Huang, Hongxuan Tang, Jingchang Chen, et~al.
\newblock {DeepSeek Elastic Compute (DSec)}: A sandbox infrastructure for
  effective agentic training at scale, 2026.
\newblock arXiv:2609.22978.

\bibitem{sdfm}
Andres Lagar-Cavilla, Junwhan Ahn, Suleiman Souhlal, Neha Agarwal, Radoslaw
  Burny, Shakeel Butt, Jichuan Chang, Ashwin Chaugule, Nan Deng, Junaid Shahid,
  Greg Thelen, Kamil~Adam Yurtsever, Yu~Zhao, and Parthasarathy Ranganathan.
\newblock Software-defined far memory in warehouse-scale computers.
\newblock In {\em Proceedings of the 24th ACM International Conference on
  Architectural Support for Programming Languages and Operating Systems
  (ASPLOS)}, 2019.

\bibitem{marvin}
Niel Lebeck, Arvind Krishnamurthy, Henry~M. Levy, and Irene Zhang.
\newblock End the senseless killing: Improving memory management for mobile
  operating systems.
\newblock In {\em Proceedings of the USENIX Annual Technical Conference (USENIX
  ATC)}, pages 873--887, 2020.

\bibitem{copilot}
Banruo Liu, Haoran Qiu, {\'I}{\~n}igo Goiri, Rodrigo Fonseca, Ricardo
  Bianchini, and Esha Choukse.
\newblock Agentic coding in the wild: Characterizing {GitHub Copilot} traces at
  production scale, 2026.
\newblock arXiv:2608.00101.

\bibitem{tmo}
Johannes Weiner, Niket Agarwal, Dan Schatzberg, Leon Yang, Hao Wang, Blaise
  Sanouillet, Bikash Sharma, Tejun Heo, Mayank Jain, Chunqiang Tang, and
  Dimitrios Skarlatos.
\newblock {TMO}: Transparent memory offloading in datacenters.
\newblock In {\em Proceedings of the 27th ACM International Conference on
  Architectural Support for Programming Languages and Operating Systems
  (ASPLOS)}, 2022.

\bibitem{tenon}
Yifan Zhang, Xinkui Zhao, Ruixin Huang, Lezhuo Xuan, Dianyu Wang, Siying Sun,
  Xiaoyi Li, Hengxuan Lou, Guanjie Cheng, Naibo Wang, and Chang Liu.
\newblock {TenonAgent}: Virtualizing execution residency for
  memory-oversubscribed {LLM} agents, 2026.
\newblock arXiv:2611.00051.

\bibitem{agentcgroup}
Yusheng Zheng, Jiakun Fan, Quanzhi Fu, Yiwei Yang, Wei Zhang, and Andi Quinn.
\newblock {AgentCgroup}: Understanding and controlling {OS} resources of {AI}
  agents, 2026.
\newblock arXiv:2602.09345 [cs.OS].

\bibitem{tracelab}
Kan Zhu, Mathew Jacob, Chenxi Ma, Yi~Pan, Stephanie Wang, Arvind Krishnamurthy,
  and Baris Kasikci.
\newblock {TraceLab}: Characterizing coding agent workloads for {LLM} serving,
  2026.
\newblock arXiv:2606.30560.

\end{thebibliography}
\end{document}